\documentclass[letterpaper]{article}
\usepackage{aaai2027}
\usepackage[hyphens]{url}
\usepackage{graphicx}
\usepackage{natbib}
\usepackage{caption}
\usepackage{algorithm}
\usepackage{algorithmic}

\usepackage{newfloat}
\usepackage{listings}

\DeclareCaptionStyle{ruled}{labelfont=normalfont,labelsep=colon,strut=off}
\floatstyle{ruled}
\newfloat{listing}{tb}{lst}{}
\floatname{listing}{Listing}
\usepackage{booktabs}
\usepackage{microtype}
\usepackage{graphicx}
\usepackage{subcaption}
\usepackage{booktabs}
\usepackage{url}            
\usepackage{booktabs}
\usepackage{amsfonts}      
\usepackage{nicefrac}       
\usepackage{microtype}      
\usepackage{xcolor}
\usepackage{graphicx}

\usepackage{multirow}
\usepackage{graphicx}
\usepackage{amsmath}
\usepackage{colortbl}
\usepackage{titletoc}  
\usepackage{minitoc} 
\usepackage{xcolor}
\definecolor{gainsboro}{RGB}{233,233,233}

\newcommand{\proposed}{\textsf{SGCR-Vid}}
\providecommand{\proposed}{Ours}
\newcommand{\msub}[2]{#1$_{\text{\tiny\itshape #2}}$}

\title{When Data Scaling isn’t Enough: Leveraging Video Scene Graphs \\to Improve Compositional Reasoning in Video-Language Models}

\author{
    Kibum Kim\textsuperscript{\rm 1},
    Kyle Min\textsuperscript{\rm 2},
    Eduardo Escoto\textsuperscript{\rm 3},
    Yueqi Wang\textsuperscript{\rm 3},
    Julian McAuley\textsuperscript{\rm 3},
    Chanyoung Park\textsuperscript{\rm 1}\corresponding
}
\affiliations{
    \textsuperscript{\rm 1}Korea Advanced Institute of Science and Technology (KAIST)\\
    \textsuperscript{\rm 2}Oracle\\
    \textsuperscript{\rm 3}University of California, San Diego\\
    \{kb.kim, cy.park\}@kaist.ac.kr, kyle.min@oracle.com, \{eduardo, yuw311, jmcauley\}@ucsd.edu
}

\begin{document}

\maketitle

\begin{abstract}
Recent research in Video-Language Models has primarily focused on developing Video Foundation Models (ViFMs) by scaling video-text pair datasets. Meanwhile, the compositional reasoning abilities of ViFMs have gained increasing attention, raising a key question:
\textit{\textbf{Does scaling video-text pairs consistently enhance compositional reasoning?}} 
Based on our finding that scaling does not necessarily lead to improvements in compositional reasoning,
we explore whether this ability can be enhanced using a small, high-quality dataset instead of relying on dataset scaling. To this end, we focus on video scene graph (VidSG) datasets, 
and propose \proposed{}, a method designed to effectively leverage this information.
Specifically, \proposed{} consists of two branches: the Text-based Scene Graph branch, which converts VidSG into text format and generates negative samples; and the Visual-based Scene Graph branch, which incorporates structured visual relational information into video embeddings. To evaluate the effectiveness of \proposed{}, we apply it to two state-of-the-art ViFMs (ViCLIP and InternVideo2), demonstrating significant performance improvements on compositional reasoning benchmarks (VELOCITI and VideoCon), using less than 0.5\% of the pretraining data.
Our results show that compositional reasoning can be enhanced using an extremely small-scale dataset. Our code is available at \url{https://github.com/rlqja1107/SGCR-Vid}.
\end{abstract}

\section{Introduction}
\label{sec:intro}
Video-Language Models, such as ViCLIP~\cite{wang2023internvid} and VideoCLIP~\cite{xu2021videoclip}, which map video and text into a shared representation space, 
have shown significant progress in recent years
~\cite{luo2021clip4clip,lin2022frozen,rasheed2023fine}. Especially, there has been a surge of interest in the development of Video Foundation Models (ViFMs)\footnote{We focus on ViFMs trained with a contrastive learning objective, designed for discriminative tasks, rather than on Multimodal Large Language Models~\cite{kim2026and,kim2026sink} that are tailored for generative tasks.} that have demonstrated strong zero-shot performance across various video-language tasks, including video-text retrieval~\cite{luo2021clip4clip}, action recognition~\cite{lin2022frozen}, and video question answering~\cite{wang2024internvideo2}.

To enhance the generalizability of ViFMs, numerous studies~\cite{wang2023internvid,zhao2024videoprism,wang2024internvideo2} have focused on expanding video-text pair datasets to web-scale sizes, inspired by the success achieved in the image domain~\cite {radford2021learning}.
For example, InternVideo~\cite{wang2022internvideo} introduced approximately 13M video-text pairs, marking an early milestone. UMT~\cite{li2023unmasked} doubled this number to 26M pairs, followed by ViCLIP~\cite{wang2023internvid}, which increased the dataset size
to 200M pairs. More recently, VideoPrism~\cite{zhao2024videoprism} and InternVideo2~\cite{wang2024internvideo2} further scaled the dataset to over 400M pairs. These expansions have consistently led to performance improvements across general downstream tasks, such as video-text retrieval and action recognition.

\begin{figure}[t]
    \centering
    \includegraphics[width=0.95\linewidth]{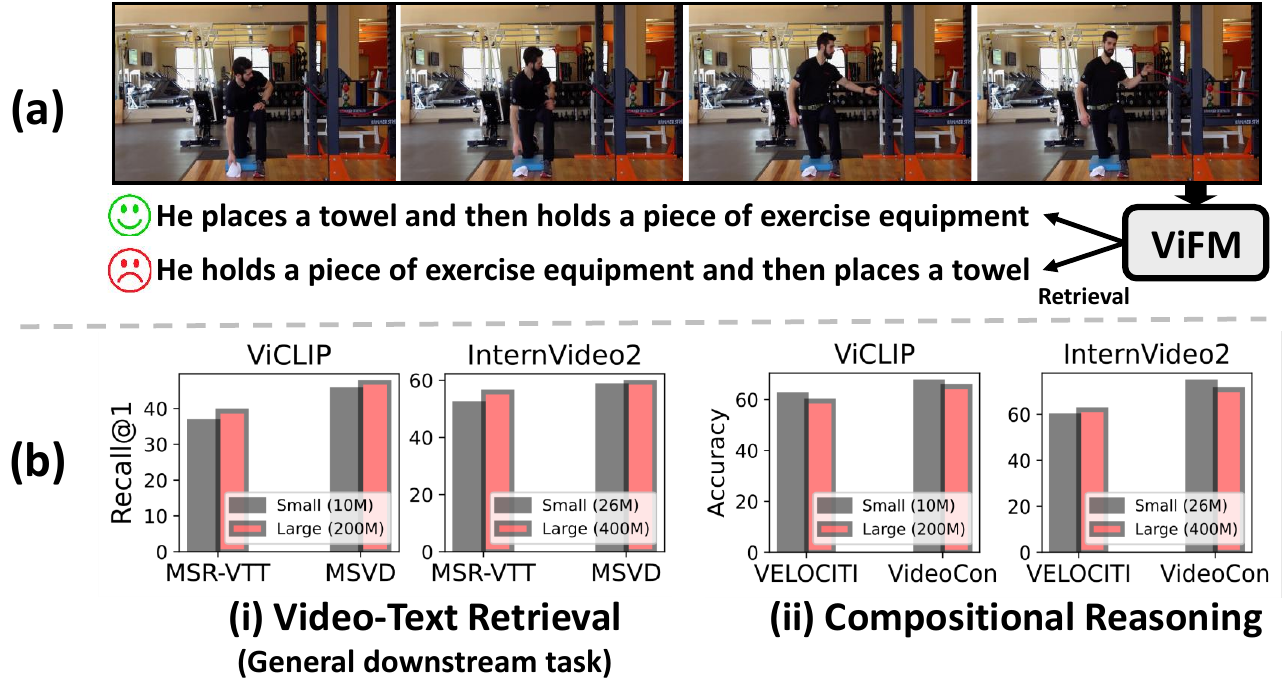}
    \vspace{-1.5ex}
    \caption{(a) An example of compositional reasoning in a ViFM. (b) Performance comparison across different data scales for two ViFMs (i.e., ViCLIP~\cite{wang2023internvid} and InternVideo2~\cite{wang2024internvideo2}), evaluated on a downstream task and compositional reasoning benchmarks. 
    }
    \label{fig:intro}
    \vspace{-3.5ex}
\end{figure}

Another line of research on ViFMs~\cite{saravanan2025,kim2025videocomp,bansal2024videocon,madasu2024icsvr} has emphasized the importance of \textit{compositional reasoning}—the ability to understand complex, structured concepts such as inter-object relationships (e.g., action and spatial relationships) and their temporal relationships within open-world videos. As illustrated in Figure~\ref{fig:intro}(a), compositional reasoning goes beyond simply recognizing actions like \textsf{placing a towel} or \textsf{holding a piece of exercise equipment}; it requires understanding the temporal relationships between these actions. This capability is essential for real-world applications that demand advanced scene understanding~\cite{qiu2024step}. Despite its importance, several studies~\cite{madasu2024icsvr,saravanan2025,kim2025videocomp,li2024vitatecs,kesen2023vilma} have demonstrated that existing ViFMs struggle with compositional reasoning. For example, ICSVR~\cite{madasu2024icsvr} revealed object-level bias in ViFMs by systematically evaluating their performance on syntactic, relation, and object-level reasoning tasks. 
Recently, VELOCITI~\cite{saravanan2025} introduced benchmark datasets specifically designed to assess compositional reasoning in ViFMs and found that their performance was often close to random guessing.
Although the importance of this issue is increasingly recognized, effective methodological approaches to address it remain limited.

Building on the aforementioned studies on dataset scaling and compositional reasoning, we pose the following research question: \textit{Does scaling up the video-text pair datasets consistently enhance the compositional reasoning ability of ViFMs?} To investigate this, we evaluate two state-of-the-art ViFMs (i.e., ViCLIP~\cite{wang2023internvid} and InternVideo2~\cite{wang2024internvideo2}) trained at different data scales
on (i) a general downstream task (video–text retrieval task using MSRVTT~\cite{xu2016msr} and MSVD~\cite{chen2011collecting}) and (ii) compositional reasoning benchmarks (VELOCITI~\cite{saravanan2025} and VideoCon~\cite{bansal2024videocon}).
As shown in Figure~\ref{fig:intro}(b), we observe that scaling the dataset size consistently boosts performance on the general downstream task, whereas it does not lead to consistent improvements in compositional reasoning. This suggests that while scaling helps ViFMs learn a broader vocabulary of objects and actions, thereby improving generalizability, it does not inherently improve their ability to reason over fine-grained, structured concepts. We hypothesize that this is because compositional reasoning requires a high-level, complex understanding beyond simple video-text matching. Nevertheless, as video-text pair datasets are scaled, they often contain an increasing number of repetitive and low-complexity associations, which can cause models to overfit to frequent and simplistic patterns, thereby hindering them from performing complex reasoning.

Motivated by these insights, we aim to explore whether compositional reasoning in ViFMs can be enhanced by leveraging a small amount of high-quality data that explicitly captures complex inter-object relationships, rather than simply scaling up low-complexity video-text pair datasets.
\textcolor{black}{To this end, we employ video scene graph (VidSG) datasets where structured and detailed representations of inter-object relationships and their temporal dynamics are provided.} Specifically, we propose \textbf{S}cene \textbf{G}raph-based \textbf{C}ompositional \textbf{R}easoning for \textbf{Vid}eo Foundation Models (\proposed{}), a method designed to enhance the compositional reasoning capabilities of ViFMs by effectively 
{leveraging}
rich relational\footnote{Hereafter, we use ``inter-object relationships'' and ``relation'' interchangeably.} information. \proposed{} consists of two main branches: 1) the Text-based Scene Graph (TSG) branch, which converts video scene graphs into natural language and generates negative samples to help ViFMs understand structured relational information at a fine-grained level. 2) the Visual-based Scene Graph (VSG) branch, which enriches video embeddings by integrating structured visual relational information from VidSGs.

To evaluate the effectiveness of \proposed{}, we apply it to two state-of-the-art ViFMs (ViCLIP and InternVideo2).
Our results demonstrate that \proposed{} significantly improves performance on compositional reasoning benchmarks (VELOCITI~\cite{saravanan2025} and VideoCon~\cite{bansal2024videocon}), while merely using less than 0.5\% (i.e., 41K samples) of the size of the training data used for pretraining.
This highlights the potential of enhancing compositional reasoning with a small, high-quality dataset. Moreover, \proposed{} remains competitive on general downstream tasks, confirming that it enhances compositional reasoning without significantly compromising the generalizability of existing ViFMs.
Our contributions can be summarized as follows: 
\begin{itemize}
\setlength{\itemsep}{0pt}
    \item We identify that while scaling video-text pair datasets can improve the performance of ViFMs on general downstream tasks, it does not necessarily improve their compositional reasoning abilities.
    \item We propose \proposed{}, a method that effectively leverages a small, high-quality VidSG dataset to {capture} 
rich, structured relational information.
    \item We achieve significant improvements in compositional reasoning performance on VELOCITI and VideoCon using less than 0.5\% of the pretraining data scale, without compromising generalizability.
\end{itemize}

\section{Related Works}
\noindent \textbf{Video Foundation Models. }
Video Foundation Models (ViFMs) have attracted significant attention due to their remarkable zero-shot performance across multiple video-language tasks. To improve the generalizability of ViFMs, they have focused on collecting and scaling the video-text pair datasets, with which the video-language models are trained.
Specifically, InternVideo~\cite{wang2022internvideo} was trained on 13M pairs, OmniVL~\cite{wang2022omnivl} on 17M pairs, and LAVENDER~\cite{li2023lavender} on 30M pairs. 
As the datasets grew in size,
UMT~\cite{li2023unmasked} collected 26M pairs, VideoCLIP~\cite{xu2021videoclip} leveraged HowTo100M~\cite{miech2019howto100m} with 100M pairs, and VIOLET~\cite{fu2021violet} further extended with the YT-Temporal~\cite{zellers2021merlot} dataset, reaching a total of 185M pairs. In pursuit of web-scale datasets, ViCLIP~\cite{wang2023internvid} released the InternVid dataset with 200M pairs for model training. More recently, VideoPrism~\cite{zhao2024videoprism} and InternVideo2~\cite{wang2024internvideo2} have scaled their datasets over 400M pairs. 
In this paper, we highlight the limitations of relying solely on data scaling to enhance compositional reasoning and investigate the potential of improving it with a small amount of high-quality data.

\smallskip
\noindent \textbf{Compositional Reasoning.}
Compositional reasoning refers to the ability to understand structured
concepts in language, as well as their alignment to the visual scenes.
In the video domain, research has mainly focused on providing benchmark
datasets to evaluate the compositional reasoning of existing ViFMs.
VITATECS~\cite{li2024vitatecs} and VideoComp~\cite{kim2025videocomp}
generate counterfactual descriptions based on the temporal aspect of videos
to evaluate ViFMs. Meanwhile, ICSVR~\cite{madasu2024icsvr} releases datasets
for evaluating syntactic, relational, and object-level reasoning.
VideoCon~\cite{bansal2024videocon} provides a dataset that evaluates
compositional reasoning by considering various factors, including
attributes, actions, and the temporality of actions.
VELOCITI~\cite{saravanan2025} evaluates compositional reasoning by
segmenting the assessment into agent, action, and event chronology.
On the other hand, methods that improve compositional reasoning have been mainly
studied in the image domain~\cite{zhang2024contrasting,sahin2024enhancing,kim2026compodistill}, where SGVL~\cite{herzig2023incorporating}
leverages the scene graphs of Visual Genome~\cite{krishna2017visual}.
Departing from both lines, we introduce a method that enhances the
compositional reasoning of ViFMs using a small amount of video scene graph
data, where the temporal dimension requires modeling relations
\emph{across} multiple scene graphs rather than within a single one.
For additional related work on Scene Graphs for ViFMs, please refer
to Appendix A.

\section{Preliminary}
In this section, we briefly review the video foundation models (ViFMs), {which are generally trained with a contrastive learning objective~\cite{wang2024internvideo2,zhao2024videoprism} and the structure of video scene graph datasets~\cite{shang2017video}.}

\smallskip
\noindent \textbf{Video Foundation Models (ViFMs). }ViFMs are generally trained on an extensive video-text pair dataset $\{(\mathit{V_i,C_i})\}_{\mathit{i}=1}^{\mathit{N}}$, where $\mathit{N}$ is the number of pairs, $\mathit{V_i}$ is a video and $\mathit{C_i}$ is the corresponding text caption. 
ViFMs generally consist of video encoder and text encoder  that extract the video embedding $\textbf{v}_i$ and text embedding $\textbf{c}_i$, respectively. 
For the video encoder, given a video $\mathit{V}=[\mathit{I^1,I^2,...,I^T}]$, where $\mathit{I^t}$ is the $\mathit{t}$-th frame,  Vision Transformer (ViT)~\cite{dosovitskiy2020image} is employed. Specifically, with the randomly sampled frames $[\mathit{\hat{I}^1, \hat{I}^2, ..., \hat{I}^{T'}}]$, where $\mathit{\hat{I}\in V}$ and $\mathit{T'\leq T}$, $\mathit{M}$ non-overlapped patch tokens for each frame are extracted, followed by concatenation across all video frames. It is formally described as follows:
\begin{equation}
\small
\mathit{z} = [\mathit{z}_{[\text{CLS}]}, \mathit{P^1, P^2, ..., P^{T'}}],
\end{equation}
where $\mathit{z}_{[\text{CLS}]}\in \mathbb{R}^{d_p}$ is a CLS token,  $\mathit{P}^{\mathit{t}}\in \mathbb{R}^{M \times \mathit{d_p}}$ is a set of patch tokens added with temporal positional embedding for the $\mathit{t}$-th frame, $\mathit{d_p}$ is the feature dimension for a patch token, and [,] is the concatenation operation. 
Given the video embedding $\mathbf{v}$, extracted from the video $\mathit{V}$ via ${\mathit{z}}_{[\text{CLS}]}$, and the text embedding $\mathbf{c}$ from the text $C$, the contrastive learning objective $\mathcal{L}_{\text{con}}$ is used to update the trainable parameters of the video and text encoders.

\begin{figure*}[t]
    \centering
    \includegraphics[width=0.82\textwidth]{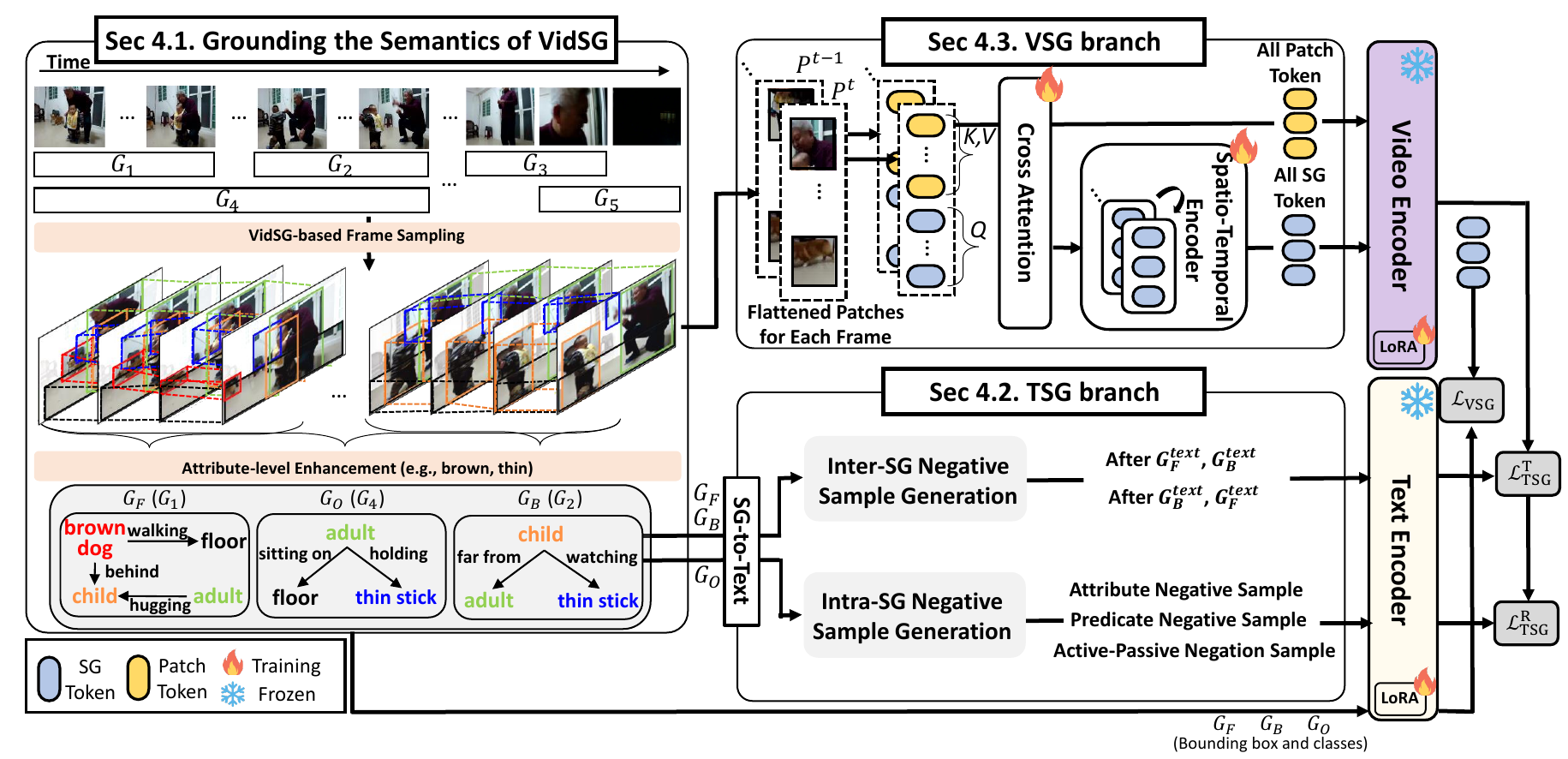}
    \vspace{-2.0ex}
    \caption{Overall framework of \proposed{}. Given the rich, structured VidSG dataset, we sample the frames and assign object attributes based on the VidSG-based Frame Sampling and Attribute-level Enhancement, respectively (Section~\ref{sec:process_scene}). With the grounded VidSG, the TSG branch converts the VidSG into text and applies two negative sample generation (Section~\ref{sec:tsg_branch}). Meanwhile, the VSG branch integrates visual structured relational information into the video embeddings (Section~\ref{sec:vsg_branch}).}
    \label{fig:overall_framework}
    \vspace{-2.5ex}
\end{figure*}

\smallskip
\noindent \textbf{Video Scene Graphs (VidSGs)}. A VidSG dataset captures the structured inter-object relationships within videos. Specifically,
{a video $\mathit{V}$}
contains multiple clip-level scene graphs (SGs), denoted as $\{(\mathit{G_g)}\}_{\mathit{g=1}}^{\mathit{N_{G}}}$, where $\mathit{N_{G}}$ is the number of SGs. 
Each scene graph $\mathit{G_g}$ contains a set of relational triplets $\{<$\textsf{subject}, \textsf{predicate}, \textsf{object}$>\}$,
grounded within a continuous frame interval $[\mathit{I^{k_g},I^{e_g}}]$, where $\mathit{k_g}$ and $\mathit{e_g}$ indicate the starting and ending frame indices of the clip, respectively. 
In each triplet, the \textsf{subject} and \textsf{object} are associated with entity class labels and their corresponding bounding-box trajectories, both spanning the same frame interval $[\mathit{I^{k_g},I^{e_g}}]$, which specifies the temporal extent over which they appear. The \textsf{predicate} represents the relationship between the \textsf{subject} and \textsf{object} over the frame interval $[\mathit{I^{k_g},I^{e_g}}]$, and is associated with a relationship label. 
It is important to note that various temporal relationships exist among SGs: they may partially overlap (e.g., $\mathit{G_3}$, $\mathit{G_5}$), be fully nested within one another (e.g., $\mathit{G_1}$, $\mathit{G_4}$), or have no overlap at all (e.g., $\mathit{G_1}$, $\mathit{G_2}$). Here, $\mathit{G_1}$ to $\mathit{G_5}$ refer to the example SGs shown in Figure~\ref{fig:overall_framework}.

\section{Method: \proposed{}}
We begin by grounding the semantics of the VidSG via VidSG-based Frame Sampling and Attribute-level Enhancement (Section~\ref{sec:process_scene}). 
Next, we propose two branches: Text-based Scene Graph (TSG) branch, which converts the video scene graph structure into text format and generates negative samples, followed by contrastive learning (Section~\ref{sec:tsg_branch}), and Visual-based Scene Graph (VSG) branch, which incorporates structured visual scene graph into video embedding {to enhance the video encoder} (Section~\ref{sec:vsg_branch}). Finally, we outline the training and inference stage (Section~\ref{sec:training}). The overall framework is shown in Figure~\ref{fig:overall_framework} and an overview is provided in Appendix B.1 to facilitate understanding of~\proposed{}.

\subsection{Grounding the Semantics of VidSGs}
\label{sec:process_scene}
While image-based scene graph datasets~\cite{krishna2017visual} typically provide object attributes, VidSG datasets lack this information due to the high cost of annotating all frames. To effectively ground the semantics of VidSG, we adopt two key strategies.
The first is a VidSG-based Frame Sampling, designed to fully leverage the temporal dynamics inherent in VidSG. The second is Attribute-level Enhancement{, which involves extracting object attributes within the video.
}

\smallskip
\noindent \textbf{VidSG-based Frame Sampling. }Frame sampling is crucial in the video domain to capture meaningful content within a limited set of frames~\cite{jeoung2024adaptive}. A naive approach that randomly samples frames within a frame interval $[\mathit{I^{k}}, \mathit{I^{q}}]$ of $\mathit{G}$ may overlook temporal relationships between SGs and often results in selecting frames with less relational information, which in turn leads to a sub-optimal frame-sampling strategy.
To address this, we 
sample informative frames while capturing the temporal relationships by leveraging the time indices (i.e., $\mathit{k}$) of multiple SGs. Specifically, we randomly choose two non-overlapping SGs, $\mathit{G_{F}}$ and $\mathit{G_{B}}$ ($\mathit{k_{F}}<\mathit{k_{B}}$), ensuring a meaningful temporal gap between them. Moreover, among the options for selecting two non-overlapping SGs from a pool of SGs, we ensure that there is a third SG, $\mathit{G_{O}}$, whose frame interval spans both $\mathit{G_{F}}$ and $\mathit{G_{B}}$, providing key relational information for the TSG branch. From the overlapping frames of these three SGs, we uniformly sample frames $[\hat{I}^1, ...,\hat{I}^{\frac{T'}{2}}]$ from $G_F$, and the remaining frames $[\hat{I}^{\frac{T'}{2}+1}, ...,\hat{I}^{T'}]$ from $\mathit{G_B}$, thereby capturing the temporal relationships between $\mathit{G_F}$ and $\mathit{G_B}$ while ensuring that the sampled frames contain sufficient relational information. These sampled frames are then used as inputs to the TSG and VSG branches.

\smallskip
\noindent \textbf{Attribute-level Enhancement. }
{In general, blur or occlusion in videos often hinders accurate object recognition in the visual scene~\cite{wang2020robustobjectdetectionocclusion} and makes alignment with objects in the caption more challenging. Under such circumstances, object attributes play a crucial role in identifying objects and aligning them between the scene and the caption. Therefore,}
we introduce a simple yet effective attribute-level enhancement strategy. Specifically, given that each sampled frame $\hat{I}^t$ is accompanied by ground-truth (GT) bounding box annotations, we employ 
a region-to-caption generator~\cite{wu2024grit} to obtain captions for each GT bounding box, followed by processing these captions using the SpaCy NLP toolkit~\cite{honnibal2020spacy} to extract object attributes. 
Detailed process can be found in Appendix B.2.

\subsection{Text-based Scene Graph branch (TSG)}
\label{sec:tsg_branch}
{By applying a similar approach~\cite{doveh2023dense}— contrastive learning with generated negative captions—}
we aim to improve ViFM's understanding of relations and temporal order. Specifically, we convert the SGs into text and generate negative samples of a single SG (i.e., $\mathit{G_O}$) for \textit{Intra-SG Negative Sample Generation} to understand inter-object relationships, and of two SGs (i.e., $\mathit{G_F}$ and $\mathit{G_B}$) for \textit{Inter-SG Negative Sample Generation} to understand temporal order. To convert the SGs into text, we flatten them into sequences of subject, predicate, and object. For example, $\mathit{G_O}$ in Figure~\ref{fig:overall_framework} is converted into text as "adult sitting on floor. adult holding thin stick", which we refer to as 
$\mathit{G_O^{\mathit{Text}}}$.

\smallskip
\noindent \textbf{Intra-SG Negative Sample Generation (Relation). }
To understand the relations of $\mathit{G_O^{\mathit{Text}}}$, we generate negative samples from three perspectives: attribute, predicate, and active-passive relations. Specifically, for the \textit{attribute} negative samples, we replace attributes (e.g., \textsf{thin}) with negative ones. A straightforward approach might randomly select attributes from predefined vocabularies for each case. However, randomly selected attributes (e.g., \textsf{long}) may not be negative within the context of the video, which could impair the model's understanding of the attribute. To address this, we leverage an LLM \cite{hurst2024gpt} to predefine obvious negative attributes for each case, such as defining \textsf{thick} as a negative counterpart to \textsf{thin}. 
For \textit{predicate} negative samples, we swap predicates (e.g., \textsf{sitting on} and \textsf{holding}) with negative predicates. Similar to the attribute case, the LLM is used to predefine negative predicates to ensure validity. 
For the \textit{active-passive} negative samples, we swap the subject (e.g., \textsf{adult}) and object (e.g., \textsf{floor}) to help ViFM understand the distinction between active and passive roles within the scene. With negative samples from these three perspectives, we apply a contrastive learning objective using the positive sample, $\mathit{G_O^{Text}}$, to derive the loss $\mathcal{L}_{\text{TSG}}^{\text{R}}$. For the detailed loss function, please refer to Appendix B.4. 

\smallskip
\noindent \textbf{Inter-SG Negative Sample Generation (Temporality). }To understand the temporal order of relationships, we {generate}
negative samples using two SGs, $\mathit{G^{Text}_F}$ and $\mathit{G^{Text}_B}$. Specifically, positive samples are generated by applying temporal indicators such as \textsf{after} and \textsf{before} (e.g., After $\mathit{G^{Text}_F}$, $\mathit{G^{Text}_B}$) while negative samples are generated by reversing the order (e.g., After $\mathit{G^{Text}_B}$, $\mathit{G^{Text}_F}$). To support this, we design seven predefined templates that capture various temporal relationships, ensuring that ViFMs can understand these temporal relationships. Similar to the Intra-SG Negative Sample Generation, we apply a contrastive learning objective to the positive and negative samples, thereby deriving the $\mathcal{L}_{\text{TSG}}^{\text{T}}$ loss.
Please refer to Appendix B.5 regarding the template of temporal relationships.

In summary, the total loss in the TSG branch is described as $\mathcal{L}_{\text{TSG}}=\mathcal{L}_{\text{TSG}}^{\text{R}}+\mathcal{L}_{\text{TSG}}^{\text{T}}$.

\subsection{Visual-based Scene Graph branch (VSG)}
\label{sec:vsg_branch}

The video encoder is generally trained on large-scale video-text pair datasets to understand the context of many patch tokens $[\mathit{P^1,P^2,...P^{T'}}]$, which allows the encoder to \textit{implicitly} capture inter-object relationships. In contrast, we aim to \textit{explicitly} encode the visual, structured inter-object relationships inherent in SGs by introducing a small number of tokens. Specifically, for each sampled frame, we prepend a small number of learnable SG tokens $\mathit{Z^t_{SG}}$ to the patch tokens $\mathit{P^t}$. These SG tokens are trained to capture the structured relational information per se, and the complete sequence of tokens is defined as follows:
\begin{equation}
\begin{aligned}
\small
\mathit{z} &= [\mathit{z}_{[\text{CLS}]},\, \mathit{Z^1_{SG}},\, \mathit{P^1},\, \ldots,\, \mathit{Z^t_{SG}},\, \mathit{P^t},\, \ldots,\, \mathit{Z^{T'}_{SG}},\, \mathit{P^{T'}}], \\
\mathit{Z^{t}_{SG}} &= [\mathit{z_{SG}^1},\, \ldots,\, \mathit{z_{SG}^{S'}}] \in \mathbb{R}^{S'\times \mathit{d_p}}
\end{aligned}
\end{equation}
where $\mathit{Z^{t}_{SG}}$ is the SG tokens for the $\mathit{t}$-th frame, and $\mathit{S'}$ is the number of SG tokens per frame. Note that $\mathit{S'}$ is much smaller than the number of patch tokens $\mathit{M}$ ($\mathit{S'}$/$\mathit{M}$= 0.061). 

\smallskip
\noindent \textbf{Spatio-Temporal VidSG Encoding.}
Given that visual content changes across frames, we contextualize the SG
tokens through three lightweight stages, each of which updates only the
small set of SG tokens. First, for each frame $t$ independently, the SG
tokens $Z^{t}_{SG}$ attend to that frame's patch tokens $P^{t}$ via
cross-attention, so that each token is grounded in the visual content of
its own frame. Next, the grounded SG tokens within the same frame attend
to one another via self-attention, consolidating the intra-frame
relational structure. Finally, each frame's SG tokens attend, again via
self-attention, to those of the preceding frames in a causal manner,
capturing how inter-object relations evolve over time. The contextualized
SG tokens are then fed into the video encoder together with the patch
tokens and $z_{[CLS]}$, following the same layout as Eq.~(2), and we
denote the encoder's output for the SG tokens of the $t$-th frame as
$\bar{Z}^{t}_{SG}$.

\smallskip
\noindent \textbf{Objective Function.} We aim to encode $\mathit{G_F}$ and $\mathit{G_O}$ into $\mathit{\bar{Z}_{SG}^{1}, ..., \bar{Z}_{SG}^\frac{T'}{2}}$, while encoding $G_B$ and $G_O$ into $\mathit{\bar{Z}_{SG}^{\frac{T'}{2}+1}, ..., \bar{Z}_{SG}^{T'}}$\footnote{The VSG branch encodes all SGs within each frame to capture the full inter-object relationships.}. At the same time, we aim to ensure that the class labels for entities (i.e., subject and object) and predicates within SGs are open-vocabulary, allowing for generalization across a wide range of classes. 
{To achieve open-vocabulary functionality,} we avoid using a classifier head with fixed classes~\cite{yuan2022rlip}. Instead, 
we leverage the text embeddings of the entity classes within the batch, which are extracted from ViFM's text encoder, and compute the similarity between these embeddings and $\mathit{\bar{Z}_{SG}^t}$, thus obtaining the likelihood of entity classes. A similar approach is applied to the predicates. For spatial context of entities, we use the GT bounding boxes for the subject and object, and the predictions of them are derived by multiplying $\bar{Z}_{SG}^t\in \mathbb{R}^{S' \times d_p}$ with the learnable matrices $\mathit{W^{b}_{s}}\in\mathbb{R}^{\mathit{d_p}\times 4}$ and $\mathit{W^b_{o}} \in \mathbb{R}^{\mathit{d_p} \times 4}$, respectively.
Similar to prior works~\cite{yuan2022rlip}, we employ the Hungarian matching algorithm~\cite{kuhn1955hungarian} to match the GT triplets in the $\mathit{t}$-th frame with $\mathit{\bar{Z}_{SG}^t}$, thereby computing the matching loss $\mathcal{L}_{\text{VSG}}$. For details on the matching cost and the loss computation, please refer to Appendix B.6. 
\textcolor{black}{Regarding the effectiveness of the open-vocabulary functionality compared to the fixed classifier, please refer to Appendix C.1.}

\subsection{Training and Inference}
\label{sec:training}
\noindent \textbf{Training.} To maintain the inherent knowledge of the existing ViFMs and avoid overfitting to the small amount of VidSG data, we include a subset of the video-text pair dataset (i.e., InternVid~\cite{wang2023internvid}) used during pretraining, and derive the loss (i.e., $\mathcal{L}_{\text{con}}$). The model is trained end-to-end with the following loss function:
\begin{equation}
\small
\mathcal{L}=\mathcal{L}_{\text{con}}+\mathcal{L}_{\text{TSG}}+\alpha \mathcal{L}_{\text{VSG}},
\end{equation}
where $\alpha$ is a hyperparameter that controls the weight.
Furthermore, we apply the LoRA~\cite{hu2022lora}, an efficient fine-tuning strategy during training to reduce the computational resource requirements.

\smallskip
\noindent \textbf{Inference on the VSG branch.} 
\textcolor{black}{During inference, the evaluation datasets provide only raw videos without GT scene graph annotations. Therefore, for the frame sampling, we adopt the standard uniform sampling strategy—commonly used in prior works~\citep{wang2024internvideo2,wang2023internvid}—to ensure consistent and fair evaluation across baselines.
Given the sampled frames, the SG tokens, trained via the scene graph loss $\mathcal{L}_{\text{VSG}}$ to capture structured relational information, are directly inferred from visual frames through Spatio-Temporal VidSG Encoding. These tokens implicitly encode scene graph semantics and are integrated into the [CLS] token, thereby yielding the enriched video embedding.} 

\begin{table*}[t]
\centering
\begin{minipage}[t]{0.66\textwidth}
    \centering
    \setlength{\tabcolsep}{2.5pt}
    \resizebox{0.99\textwidth}{!}{
    \begin{tabular}{l|c@{\hskip -6pt}c@{\hskip -6pt}c@{\hskip -6pt}c@{\hskip -6pt}c@{\hskip -6pt}c@{\hskip -6pt}c|c}
    \toprule
    \multicolumn{1}{c|}{\multirow{2}{*}{\textbf{Model}}} & \multicolumn{3}{c}{\textbf{Agent Test}} & \multicolumn{3}{c}{\textbf{Action Test}} & \multirow{2}{*}{\textbf{Chrono}} & \multirow{2}{*}{\textbf{Avg.}} \\
    \multicolumn{1}{c|}{} & \textbf{Iden} & \textbf{Bind} & \textbf{Coref} & \textbf{Adv} & \textbf{Bind} & \textbf{Modif} & & \\ \midrule\midrule
    Random & 50.0 & 50.0 & 50.0 & 50.0 & 50.0 & 50.0 & 50.0 & 50.0 \\ \midrule
    $\text{CLIP}_{\tiny\textit{400M}}$~\cite{radford2021learning} & 77.6 & 56.3 & 52.6 & 64.0 & 57.6 & 52.1 & 49.4 & 58.5 \\
    $\text{NegCLIP}_{\tiny\textit{2.9M}}$~\cite{yuksekgonul2022and} & 83.4 & 55.6 & 50.5 & 61.8 & 52.3 & 61.1 & 51.2 & 59.4 \\
    $\text{Owl-Con}_{\tiny\textit{165K}}$~\cite{bansal2024videocon} & 67.4 & 44.6 & 50.0 & 73.0 & 51.1 & 63.2 & 45.6 & 56.4 \\
    $\text{ViFi-CLIP}_{\tiny\textit{400K}}$~\cite{rasheed2023fine} & 82.3 & 58.7 & 54.6 & 63.0 & 59.3 & 60.5 & 49.8 & 61.2 \\
    $\text{CLIP-ViP}_{\tiny\textit{100M}}$~\cite{xue2022clip} & 75.3 & 52.4 & 55.7 & 70.2 & 53.5 & 51.2 & 48.5 & 58.1 \\
    $\text{ViCLIP}_{\tiny\textit{200M}}$~\cite{wang2023internvid} & 83.0 & 55.7 & 52.9 & 59.4 & 59.4 & 58.8 & 53.3 & 60.3 \\
    $\text{InternVideo2}_{\tiny\textit{400M}}$~\cite{wang2024internvideo2} & 85.8 & 53.7 & 51.9 & 69.4 & 55.8 & 62.8 & 54.6 & 62.0 \\
    Video-ColBERT~\cite{reddy2025video} & 74.7 & 57.8 & 48.6 & 61.2 & 56.2 & 57.0 & 48.5 & 57.7 \\
    $\text{MobileViCLIP}_{\tiny\textit{10M}}$~\cite{yang2025mobileviclip} & 86.4 & 55.3 & 50.2 & 70.0 & 55.5 & 60.1 & 52.0 & 61.4 \\ \midrule
    $\text{ViCLIP}_{\tiny\textit{10M}}$ & 84.9 & 58.3 & 53.4 & 66.8 & 58.3 & 60.3 & 51.9 & 62.0 \\
    \;+$\text{\proposed{}}_{\tiny\textit{41K (9K is VidSG)}}$
      & \hspace{3.1ex}$\textbf{87.8}_{\textcolor{blue}{+2.9}}$
      & \hspace{3.4ex}$\textbf{59.6}_{\textcolor{blue}{+1.3}}$
      & \hspace{3.6ex}$51.7_{\textcolor{red}{-1.7}}$
      & \hspace{3.3ex}$67.2_{\textcolor{blue}{+0.4}}$
      & \hspace{3.4ex}$\textbf{59.9}_{\textcolor{blue}{+1.6}}$
      & \hspace{3.6ex}$\textbf{65.8}_{\textcolor{blue}{+5.5}}$
      & \hspace{3.3ex}$53.5_{\textcolor{blue}{+1.6}}$ & 63.6 \\ \midrule
    $\text{InternVideo2}_{\tiny\textit{26M}}$ & 80.7 & 52.4 & 53.6 & 61.8 & 55.4 & 58.8 & 53.3 & 59.4 \\
    \;+$\text{\proposed{}}_{\tiny\textit{41K (9K is VidSG)}}$
      & \hspace{3.8ex}$82.1_{\textcolor{blue}{+1.4}}$
      & \hspace{3.7ex}$54.4_{\textcolor{blue}{+2.0}}$
      & \hspace{3.7ex}$\textbf{56.2}_{\textcolor{blue}{+2.6}}$
      & \hspace{4.5ex}$\textbf{74.8}_{\textcolor{blue}{+13.0}}$
      & \hspace{3.5ex}$58.0_{\textcolor{blue}{+2.6}}$
      & \hspace{3.5ex}$62.6_{\textcolor{blue}{+3.8}}$
      & \hspace{3.6ex}$\textbf{57.9}_{\textcolor{blue}{+4.6}}$ & \textbf{63.7} \\ \bottomrule
    \end{tabular}
    }
    \vspace{-1.0ex}
    \caption{Performance comparison on the VELOCITI dataset. The accuracy (\%) metric is used. The subscript in the model indicates the scale of the data used for training. We further confirm these improvements across different random seeds in Appendix C.11. }
    \label{tab:velociti}
\end{minipage}%
\hspace{0.05cm}
\begin{minipage}[t]{0.29\textwidth}
    \centering
    \setlength{\tabcolsep}{2.5pt}
    \resizebox{0.79\textwidth}{!}{
    \begin{tabular}{l|c}
    \toprule
    \multicolumn{1}{c|}{\textbf{Model}} & \textbf{Accuracy (\%)} \\ \midrule\midrule
    Random & 50.0 \\ \midrule
    $\text{CLIP}_{\tiny\textit{400M}}$ & 66.7 \\
    $\text{NegCLIP}_{\tiny\textit{2.9M}}$ & 62.2 \\
    $\text{ViFi-CLIP}_{\tiny\textit{400K}}$ & 63.6 \\
    $\text{CLIP-ViP}_{\tiny\textit{100M}}$ & 68.0 \\
    $\text{ViCLIP}_{\tiny\textit{200M}}$ & 65.1 \\
    $\text{InternVideo2}_{\tiny\textit{400M}}$ & 71.1 \\ \midrule
    $\text{ViCLIP}_{\tiny\textit{10M}}$ & 66.0 \\
    \;+$\text{\proposed{}}_{\tiny\textit{41K}}$ & \hspace{3.6ex}$70.1_{\textcolor{blue}{+4.1}}$ \\ \midrule
    $\text{InternVideo2}_{\tiny\textit{26M}}$ & 73.8 \\
    \;+$\text{\proposed{}}_{\tiny\textit{41K}}$ & \hspace{3.6ex}$\textbf{74.6}_{\textcolor{blue}{+0.8}}$ \\ \bottomrule
    \end{tabular}
    }
    \vspace{-1.0ex}
    \caption{Performance comparison on the VideoCon dataset.}
    \label{tab:video_con}
\end{minipage}
\vspace{-2.0ex}
\end{table*}

\section{Experiments}

\subsection{Experimental Setup}
\label{sec:dataset}

\smallskip
\noindent \textbf{Datasets.} For \textbf{training}, we use the VidSG datasets, a combination of VidVRD~\cite{shang2017video} and VidOR~\cite{shang2019annotating}, which have detailed annotations of object trajectories and relational information. The combination of the two datasets provides a total of 9K videos.
Regarding the video-text pair dataset, we use 32K samples selected from InternVid~\cite{wang2023internvid}, which was used for the pretraining of ViCLIP and InternVideo2 that we aim to fine-tune.
For \textbf{evaluation}, we use two benchmark datasets to evaluate the compositional reasoning of ViFMs: VELOCITI~\cite{saravanan2025} and VideoCon~\cite{bansal2024videocon}, where the ViFM is required to select between a positive caption and a negative caption\footnote{Given that this task involves a ViFM identifying the positive caption from the negative caption, the accuracy metric is applied.}. Regarding the evaluation on general downstream tasks, we use three widely used datasets—MSRVTT~\cite{xu2016msr}, MSVD~\cite{chen2011collecting}, and DiDeMo~\cite{anne2017localizing}—for the video-text retrieval task, as well as one dataset—Kinetics-400 (K400~\cite{kay2017kinetics})—for the action recognition task. For additional details about the dataset, please refer to Appendix C.2.

\smallskip
\noindent \textbf{Implementation Details. }We apply \proposed{} to two state-of-the-art ViFMs: ViCLIP~\cite{wang2023internvid} trained on a 10M pretraining dataset (i.e., InternVid~\cite{wang2023internvid}), and InternVideo2~\cite{wang2024internvideo2}, trained on a 26M pretraining dataset (i.e., InternVid and WebVid~\cite{bain2021frozen}). For further details and the cost of~\proposed{}, please refer to Appendix C.3.

\smallskip
\noindent \textbf{Baseline.} Please refer to Appendix C.4.

\subsection{Results on Compositional Reasoning}
\label{sec:quant_compo}

\smallskip
\noindent \textbf{VELOCITI: }Table~\ref{tab:velociti} shows the performance comparison between \proposed{} and the baselines on the VELOCITI dataset. We have the following observations. \textbf{1)} The performance of most baselines is generally subpar, except for Agent Iden, which is a relatively simple task of recognizing the entity. It indicates a need for further exploration of methodologies to enhance compositional reasoning. 
\textbf{2)} Despite the efforts of the baselines trying to scale the data,
scaling within the same model family does not consistently improve
compositional reasoning. Specifically, ViCLIP degrades with scale on both
benchmarks, and InternVideo2 also degrades on VideoCon. We note that InternVideo2 on VELOCITI is the only case in our
study where scaling brings an improvement, which indicates that scaling is
not uniformly unhelpful; nevertheless, the majority of the backbone--benchmark pairs move in the
direction opposite to the downstream-task trend observed in Figure~1(b),
supporting our claim that scaling alone is not sufficient for compositional
reasoning.
\textbf{3)} \proposed{} significantly improves performance across various semantic concepts, demonstrating its effectiveness of leveraging the rich relational information even with a small amount of data. Beyond the simple expansion of video-text pair data with low-complexity patterns, it suggests that even an extremely small size of data (i.e., 9K), yet providing rich relational information, can boost the compositional reasoning capabilities of ViFMs. 
\textcolor{black}{Regarding the discussion of slight performance drop in Agent Coref for $\text{ViCLIP}_{\tiny 10M}$+\proposed{}, please refer to Appendix C.5.}
Furthermore, \proposed{} consistently improves compositional reasoning regardless of
the backbone's pretraining scale, as discussed in Appendix C.6.

\smallskip
\noindent \textbf{VideoCon: }Table~\ref{tab:video_con} shows the results on the VideoCon dataset. Similar to our observations in the VELOCITI dataset, scaling the data does not consistently increase the performance regarding the compositional reasoning, which further supports our claim discussed in Section~\ref{sec:intro}. Furthermore, when applying \proposed{} to ViCLIP and InternVideo2, we observed consistent performance improvements, further confirming the effectiveness of our proposed method.

\begin{table}[t]
\centering
\resizebox{.86\linewidth}{!}{%
\begin{tabular}{l|cccccc|c|c}
\toprule
\multicolumn{1}{c|}{\multirow{2}{*}{\textbf{Model}}} & \multicolumn{2}{c}{\textbf{MSRVTT}} & \multicolumn{2}{c}{\textbf{MSVD}} & \multicolumn{2}{c|}{\textbf{DiDeMo}} & \multirow{2}{*}{\textbf{K400}} & \multirow{2}{*}{\textbf{Avg.}} \\
\multicolumn{1}{c|}{} & \textbf{T2V} & \textbf{V2T} & \textbf{T2V} & \textbf{V2T} & \textbf{T2V} & \textbf{V2T} & & \\
\midrule\midrule
\msub{ViCLIP}{200M}        & \textbf{39.3} & \textbf{39.5} & \textbf{47.3} & \textbf{70.0} & \textbf{17.1} & 25.5          & \textbf{59.8} & \textbf{42.6} \\
\msub{ViCLIP}{10M}         & 37.2          & 37.0          & 44.1          & 68.4          & 16.8          & \textbf{25.7} & 57.6          & 41.0          \\
\;+\msub{\proposed{}}{41K} & 38.4          & 37.0          & 44.5          & 66.3          & 16.8          & 24.4          & 56.6          & 40.6          \\
\midrule
\msub{InternVideo2}{400M}  & \textbf{51.9} & \textbf{53.7} & \textbf{59.3} & 83.1          & \textbf{57.9} & \textbf{57.1} & \textbf{72.7} & \textbf{62.2} \\
\msub{InternVideo2}{26M}   & 49.6          & 52.1          & 58.9          & 83.9          & 51.0          & 54.5          & 66.9          & 59.6          \\
\;+\msub{\proposed{}}{41K} & 50.4          & 50.8          & 58.1          & \textbf{84.2} & 51.3          & 54.4          & 65.1          & 59.2          \\
\bottomrule
\end{tabular}%
}
\vspace{-1.5ex}
\caption{Performance comparison on downstream tasks under the zero-shot setting. Recall@1 is reported for all tasks.}
\label{tab:downstream}
\vspace{-2.0ex}
\end{table}

\begin{figure*}[t]
    \centering
    \includegraphics[width=0.83\linewidth]{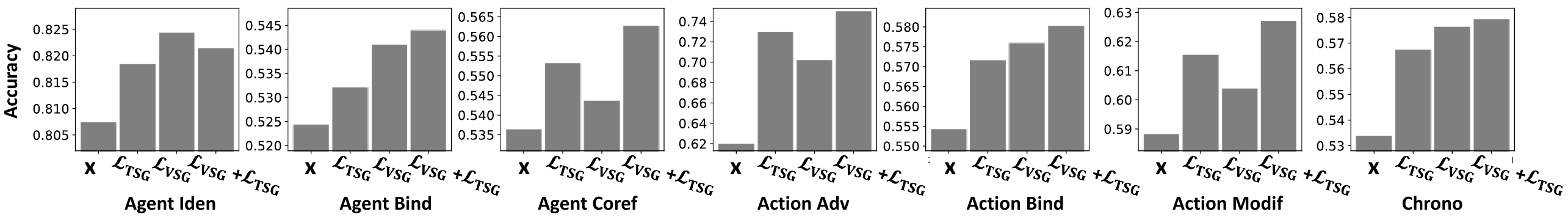}
    \vspace{-1.5ex}
    \caption{Ablation studies on VELOCITI using InternVideo2.}
    \vspace{-3.0ex}
    \label{fig:ablation}
\end{figure*}

\subsection{Results on Downstream Tasks}
\label{sec:downstream_task}
To evaluate the performance of~\proposed{} on general downstream tasks, we conducted experiments on video-text retrieval and action recognition using widely used benchmark datasets. As shown in Table~\ref{tab:downstream}, we have the following observations: \textbf{1)} Comparing models trained on the same dataset but with different scales (e.g., $\text{ViCLIP}_{\tiny 200M}$ vs. $\text{ViCLIP}_{\tiny 10M}$), training with the larger data scale generally leads to performance improvement on general downstream tasks, indicating that increasing data scale enhances the generalizability of ViFMs. \textbf{2)} The average performance of \proposed{} drops by less than 1\% compared to its corresponding backbone model, demonstrating that \proposed{} remains competitive while maintaining the ViFM's generalizability. \textcolor{black}{Regarding the results on the video QA task, please refer to Appendix C.7.}

\subsection{In-depth Analysis}

\noindent \textbf{Ablation Studies.}
In Figure~\ref{fig:ablation}, to understand the effectiveness of each branch of \proposed{}, we conduct ablation studies on the VELOCITI dataset using InternVideo2 as the baseline. Note that the variant without any branch (i.e., X) corresponds to the vanilla InternVideo2. We observe that applying the TSG branch and VSG branch separately improves performance across all concepts. This indicates that each branch can effectively enhance compositional reasoning even with a small amount of rich relational data. Moreover, when the two branches are combined, the best performance is ultimately achieved, indicating that the two branches can be integrated synergistically. For Agent Iden, applying only the VSG branch results in higher performance since it already covers the basic entity recognition, leading to no improvement when TSG and VSG are combined. \textcolor{black}{The ablation studies on the grounding semantics of VidSG are provided in Appendix C.8.}

\begin{figure}[t]
\centering
    \centering
    \includegraphics[width=0.89\linewidth]{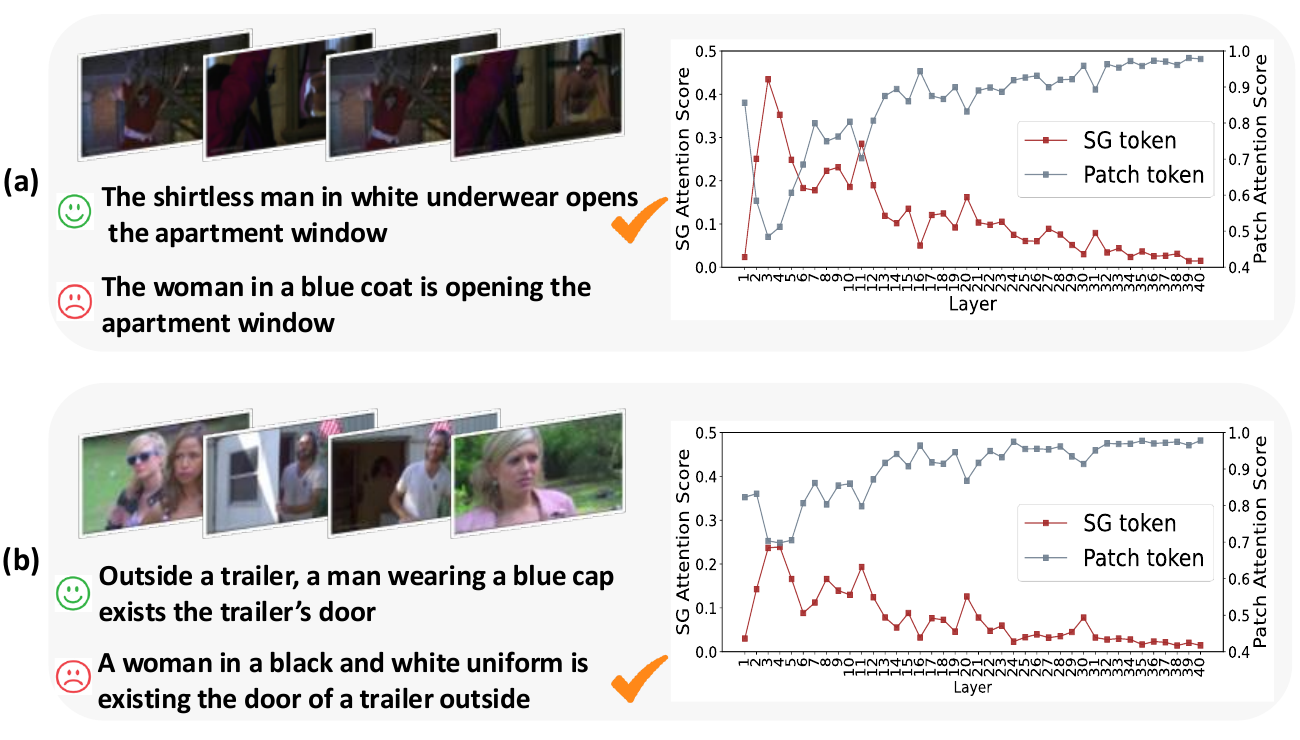}
    \vspace{-2.0ex}
    \caption{(a) Correct and (b) Incorrect predictions in the VELOCITI dataset, showing attention scores for SG and patch tokens across all layers.}
    \label{fig:quantitative}
    \vspace{-3.0ex}
\end{figure}

\smallskip
\noindent \textbf{Contribution of SG tokens. } In Figure~\ref{fig:quantitative}, to understand the contribution of SG tokens ($Z_{SG}$) compared to patch tokens ($P$) in enhancing compositional reasoning, we analyze the relative importance of each by measuring the amount of information the CLS token ($z_{\text{[CLS]}}$) in the video encoder $h$ aggregates from each in two cases: (a) correctly predicted case, and (b) incorrectly predicted case. Specifically, for each case, we track the sum of attention scores that $z_{\text{[CLS]}}$ aggregates from patch tokens and SG tokens across all layers. We observe two main patterns: \textbf{1)} In both cases (a) and (b), the contribution of SG tokens with structured information is high in lower layers (layers 2-12) while decreasing as the layer depth increases. This indicates that SG tokens play an important role in the early layers. \textbf{2)} In the correctly predicted case (a), SG tokens show a stronger contribution in the early layers compared to the incorrectly predicted case (b), indicating that SG tokens play a crucial role in compositional reasoning. 
\textcolor{black}{Regarding the additional qualitative results of this analysis, please refer to Appendix C.13.} Beyond this attention-based evidence, we verify the efficacy of SG tokens in Appendix C.9.

\begin{figure}[t]
  \centering
\includegraphics[width=0.78\linewidth]{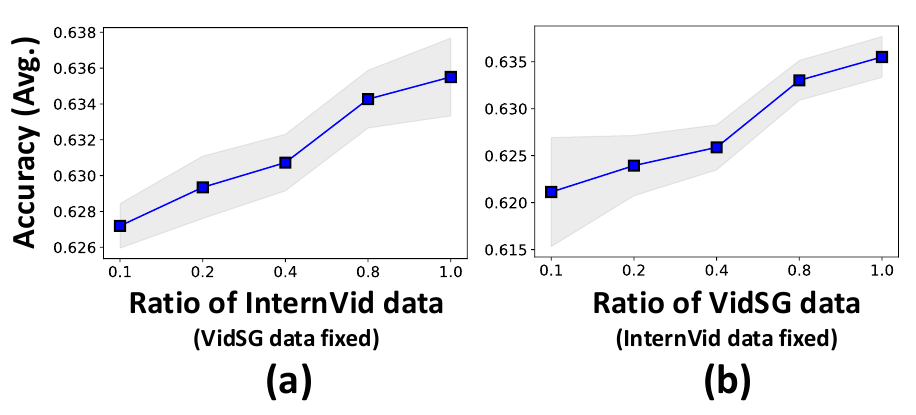}
  \vspace{-1.5ex}
  \caption{Performance across different data usage ratios.}
  \label{fig:data_ratio}
  \vspace{-2.5ex}
\end{figure}

\smallskip
\noindent \textbf{Data Usage Analysis. } In Figure~\ref{fig:data_ratio}, to study the impact of data usage within the 41K dataset (consisting of 32K InternVid and 9K VidSG samples), we conducted experiments on the VELOCITI dataset based on the $\text{InternVideo2}_{\tiny 26M}$+\proposed{} under two scenarios. First, we fixed the VidSG data at 9K while gradually increasing the proportion of InternVid data from 10\% to 100\%. Second, we fixed the InternVid data at 32K and gradually increased the portion of VidSG data. To ensure robust performance evaluation, we repeat each experiment three times with different random seeds and report the average performance along with the standard deviations (gray region). Our observations are as follows: \textbf{1)} In the first scenario (Figure~\ref{fig:data_ratio}(a)), performance increases as the amount of InternVid data increases, indicating the importance of leveraging existing training data alongside VidSG. However, 
given the marginal performance gain (from 0.8x to 1.0x data usage) and training efficiency, we cap InternVid at 32K samples in the other experiments.
\textbf{2)} In the second scenario (Figure~\ref{fig:data_ratio}(b)), performance continues to improve as more VidSG data are added, and the trend does not saturate at the current scale.
This suggests that ~\proposed{} would benefit from an automated VidSG pipeline, which could expand data volume and diversify spatio-temporal relations. We plan to explore this direction as part of future work.

\smallskip
\noindent \textbf{Isolating the Effect of Structured Modeling.}
Under an identical data budget, our structured modeling (TSG and VSG)
still improves over a contrastive-only baseline, confirming that the
gains are not merely from the additional VidSG data
(Appendix C.10).

\section{Discussion}
\textcolor{black}{Our primary goal is not to scale up high-quality datasets, but to investigate whether a relatively small yet high-quality dataset—contrary to the prevailing trend of ViFMs that simply scale up low-complexity video–text pairs—can improve compositional reasoning. To this end, we leverage publicly available video scene graph datasets, which were not originally designed for compositional reasoning, and devise our method to extract temporally-aware relational information from them through VidSG-based Frame Sampling\footnote{Please see Appendix C.8 for the impact of the frame sampling strategy.} and a two-branch modeling built upon this sampling strategy. Together, they enhance~\proposed{}'s compositional reasoning without scaling data. Extensions to Multimodal LLMs and the annotation costs of VidSG are discussed in Appendix D.
}

\section{Conclusion}
In this paper, motivated by the observation that simply scaling data size does not consistently enhance compositional reasoning, we aim to explore whether a small yet high-quality dataset can enhance the compositional reasoning of ViFMs. To this end, we focus on video scene graph (VidSG) datasets, which capture rich, structured relational information, and propose~\proposed{}, which consists of two branches: the Text-based Scene Graph branch, which converts VidSG into text and generates negative samples for fine-grained understanding; and the Visual-based Scene Graph branch, which enriches video embeddings with structured visual relational information from VidSG. Extensive experiments on VELOCITI and VideoCon demonstrate significant improvements in compositional reasoning while remaining competitive on downstream tasks at an average cost of less than one point, thereby preserving the model’s generalizability. Limitations and future work are discussed in Appendix E.

\section*{Acknowledgments}
This work was supported by Institute of Information \& Communications Technology Planning \& Evaluation (IITP) grants funded by the Korea government (MSIT) (RS-2023-00216011, Development of artificial complex intelligence for conceptually understanding and inferring like human; RS-2026-25520654, Development of On-Device Natural Language Processing-Based High-Speed Task Specification Generation Technology for Autonomous Agents).

\small
\bibliography{aaai2027}

\begin{thebibliography}{78}
\providecommand{\natexlab}[1]{#1}

\bibitem[{Anil et~al.(2023)Anil, Dai, Firat, Johnson, Lepikhin, Passos, Shakeri, Taropa, Bailey, Chen et~al.}]{anil2023palm}
Anil, R.; Dai, A.~M.; Firat, O.; Johnson, M.; Lepikhin, D.; Passos, A.; Shakeri, S.; Taropa, E.; Bailey, P.; Chen, Z.; et~al. 2023.
\newblock Palm 2 technical report.
\newblock \emph{arXiv preprint arXiv:2305.10403}.

\bibitem[{Anne~Hendricks et~al.(2017)Anne~Hendricks, Wang, Shechtman, Sivic, Darrell, and Russell}]{anne2017localizing}
Anne~Hendricks, L.; Wang, O.; Shechtman, E.; Sivic, J.; Darrell, T.; and Russell, B. 2017.
\newblock Localizing moments in video with natural language.
\newblock In \emph{Proceedings of the IEEE international conference on computer vision}, 5803--5812.

\bibitem[{Bai et~al.(2024)Bai, Wang, Gao, and Chen}]{bai2024event}
Bai, Z.; Wang, R.; Gao, D.; and Chen, X. 2024.
\newblock Event graph guided compositional spatial--temporal reasoning for video question answering.
\newblock \emph{IEEE Transactions on Image Processing}, 33: 1109--1121.

\bibitem[{Bain et~al.(2021)Bain, Nagrani, Varol, and Zisserman}]{bain2021frozen}
Bain, M.; Nagrani, A.; Varol, G.; and Zisserman, A. 2021.
\newblock Frozen in time: A joint video and image encoder for end-to-end retrieval.
\newblock In \emph{Proceedings of the IEEE/CVF international conference on computer vision}, 1728--1738.

\bibitem[{Bansal et~al.(2024)Bansal, Bitton, Szpektor, Chang, and Grover}]{bansal2024videocon}
Bansal, H.; Bitton, Y.; Szpektor, I.; Chang, K.-W.; and Grover, A. 2024.
\newblock VideoCon: Robust video-language alignment via contrast captions.
\newblock In \emph{Proceedings of the IEEE/CVF Conference on Computer Vision and Pattern Recognition}, 13927--13937.

\bibitem[{Chen and Dolan(2011)}]{chen2011collecting}
Chen, D.; and Dolan, W.~B. 2011.
\newblock Collecting highly parallel data for paraphrase evaluation.
\newblock In \emph{Proceedings of the 49th annual meeting of the association for computational linguistics: human language technologies}, 190--200.

\bibitem[{Chen et~al.(2024)Chen, Wu, Wang, Su, Chen, Xing, Zhong, Zhang, Zhu, Lu et~al.}]{chen2024internvl}
Chen, Z.; Wu, J.; Wang, W.; Su, W.; Chen, G.; Xing, S.; Zhong, M.; Zhang, Q.; Zhu, X.; Lu, L.; et~al. 2024.
\newblock Internvl: Scaling up vision foundation models and aligning for generic visual-linguistic tasks.
\newblock In \emph{Proceedings of the IEEE/CVF conference on computer vision and pattern recognition}, 24185--24198.

\bibitem[{Dosovitskiy et~al.(2020)Dosovitskiy, Beyer, Kolesnikov, Weissenborn, Zhai, Unterthiner, Dehghani, Minderer, Heigold, Gelly et~al.}]{dosovitskiy2020image}
Dosovitskiy, A.; Beyer, L.; Kolesnikov, A.; Weissenborn, D.; Zhai, X.; Unterthiner, T.; Dehghani, M.; Minderer, M.; Heigold, G.; Gelly, S.; et~al. 2020.
\newblock An image is worth 16x16 words: Transformers for image recognition at scale.
\newblock \emph{arXiv preprint arXiv:2010.11929}.

\bibitem[{Doveh et~al.(2023)Doveh, Arbelle, Harary, Herzig, Kim, Cascante-Bonilla, Alfassy, Panda, Giryes, Feris et~al.}]{doveh2023dense}
Doveh, S.; Arbelle, A.; Harary, S.; Herzig, R.; Kim, D.; Cascante-Bonilla, P.; Alfassy, A.; Panda, R.; Giryes, R.; Feris, R.; et~al. 2023.
\newblock Dense and aligned captions (dac) promote compositional reasoning in vl models.
\newblock \emph{Advances in Neural Information Processing Systems}, 36: 76137--76150.

\bibitem[{Fu et~al.(2021)Fu, Li, Gan, Lin, Wang, Wang, and Liu}]{fu2021violet}
Fu, T.-J.; Li, L.; Gan, Z.; Lin, K.; Wang, W.~Y.; Wang, L.; and Liu, Z. 2021.
\newblock Violet: End-to-end video-language transformers with masked visual-token modeling.
\newblock \emph{arXiv preprint arXiv:2111.12681}.

\bibitem[{Hendricks et~al.(2018)Hendricks, Wang, Shechtman, Sivic, Darrell, and Russell}]{hendricks2018localizing}
Hendricks, L.~A.; Wang, O.; Shechtman, E.; Sivic, J.; Darrell, T.; and Russell, B. 2018.
\newblock Localizing moments in video with temporal language.
\newblock \emph{arXiv preprint arXiv:1809.01337}.

\bibitem[{Herzig et~al.(2023)Herzig, Mendelson, Karlinsky, Arbelle, Feris, Darrell, and Globerson}]{herzig2023incorporating}
Herzig, R.; Mendelson, A.; Karlinsky, L.; Arbelle, A.; Feris, R.; Darrell, T.; and Globerson, A. 2023.
\newblock Incorporating structured representations into pretrained vision \& language models using scene graphs.
\newblock \emph{arXiv preprint arXiv:2305.06343}.

\bibitem[{Honnibal et~al.(2020)Honnibal, Montani, Van~Landeghem, Boyd et~al.}]{honnibal2020spacy}
Honnibal, M.; Montani, I.; Van~Landeghem, S.; Boyd, A.; et~al. 2020.
\newblock spaCy: Industrial-strength natural language processing in python.

\bibitem[{Hu et~al.(2022)Hu, Shen, Wallis, Allen-Zhu, Li, Wang, Wang, Chen et~al.}]{hu2022lora}
Hu, E.~J.; Shen, Y.; Wallis, P.; Allen-Zhu, Z.; Li, Y.; Wang, S.; Wang, L.; Chen, W.; et~al. 2022.
\newblock Lora: Low-rank adaptation of large language models.
\newblock \emph{ICLR}, 1(2): 3.

\bibitem[{Hurst et~al.(2024)Hurst, Lerer, Goucher, Perelman, Ramesh, Clark, Ostrow, Welihinda, Hayes, Radford et~al.}]{hurst2024gpt}
Hurst, A.; Lerer, A.; Goucher, A.~P.; Perelman, A.; Ramesh, A.; Clark, A.; Ostrow, A.; Welihinda, A.; Hayes, A.; Radford, A.; et~al. 2024.
\newblock Gpt-4o system card.
\newblock \emph{arXiv preprint arXiv:2410.21276}.

\bibitem[{Jeoung et~al.(2024)Jeoung, Huybrechts, Ganesh, Galstyan, and Bodapati}]{jeoung2024adaptive}
Jeoung, S.; Huybrechts, G.; Ganesh, B.; Galstyan, A.; and Bodapati, S. 2024.
\newblock Adaptive Video Understanding Agent: Enhancing efficiency with dynamic frame sampling and feedback-driven reasoning.
\newblock \emph{arXiv preprint arXiv:2410.20252}.

\bibitem[{Ji et~al.(2019)Ji, Krishna, Fei-Fei, and Niebles}]{ji2019action}
Ji, J.; Krishna, R.; Fei-Fei, L.; and Niebles, J.~C. 2019.
\newblock Action genome: Actions as composition of spatio-temporal scene graphs.
\newblock \emph{arXiv preprint arXiv:1912.06992}.

\bibitem[{Jin et~al.(2021)Jin, Zhao, Zhang, Zhu, He, and Zhuang}]{jin2021hierarchical}
Jin, W.; Zhao, Z.; Zhang, P.; Zhu, J.; He, X.; and Zhuang, Y. 2021.
\newblock Hierarchical cross-modal graph consistency learning for video-text retrieval.
\newblock In \emph{Proceedings of the 44th International ACM SIGIR Conference on research and development in information retrieval}, 1114--1124.

\bibitem[{Kay et~al.(2017)Kay, Carreira, Simonyan, Zhang, Hillier, Vijayanarasimhan, Viola, Green, Back, Natsev et~al.}]{kay2017kinetics}
Kay, W.; Carreira, J.; Simonyan, K.; Zhang, B.; Hillier, C.; Vijayanarasimhan, S.; Viola, F.; Green, T.; Back, T.; Natsev, P.; et~al. 2017.
\newblock The kinetics human action video dataset.
\newblock \emph{arXiv preprint arXiv:1705.06950}.

\bibitem[{Kesen et~al.(2023)Kesen, Pedrotti, Dogan, Cafagna, Acikgoz, Parcalabescu, Calixto, Frank, Gatt, Erdem et~al.}]{kesen2023vilma}
Kesen, I.; Pedrotti, A.; Dogan, M.; Cafagna, M.; Acikgoz, E.~C.; Parcalabescu, L.; Calixto, I.; Frank, A.; Gatt, A.; Erdem, A.; et~al. 2023.
\newblock Vilma: A zero-shot benchmark for linguistic and temporal grounding in video-language models.
\newblock \emph{arXiv preprint arXiv:2311.07022}.

\bibitem[{Kim et~al.(2025{\natexlab{a}})Kim, Piergiovanni, Mallya, and Angelova}]{kim2025videocomp}
Kim, D.; Piergiovanni, A.; Mallya, G.; and Angelova, A. 2025{\natexlab{a}}.
\newblock VideoComp: Advancing Fine-Grained Compositional and Temporal Alignment in Video-Text Models.
\newblock \emph{arXiv preprint arXiv:2504.03970}.

\bibitem[{Kim et~al.(2026{\natexlab{a}})Kim, Kim, Kim, Lee, and Park}]{kim2026and}
Kim, J.; Kim, K.; Kim, W.; Lee, B.-K.; and Park, C. 2026{\natexlab{a}}.
\newblock Why and when visual token pruning fails? {A} study on relevant visual information shift in {MLLMs} decoding.
\newblock In \emph{European Conference on Computer Vision}, 244--263. Springer.

\bibitem[{Kim et~al.(2026{\natexlab{b}})Kim, Kim, Seo, and Park}]{kim2026compodistill}
Kim, J.; Kim, K.; Seo, S.; and Park, C. 2026{\natexlab{b}}.
\newblock {CompoDistill}: Attention distillation for compositional reasoning in multimodal {LLMs}.
\newblock In \emph{International Conference on Learning Representations}, volume 2026, 71814--71844.

\bibitem[{Kim et~al.(2026{\natexlab{c}})Kim, Kim, Min, Wang, Moon, McAuley, and Park}]{kim2026sink}
Kim, K.; Kim, J.; Min, K.; Wang, Y.; Moon, J.; McAuley, J.; and Park, C. 2026{\natexlab{c}}.
\newblock Sink-token-aware pruning for fine-grained video understanding in efficient video {LLMs}.
\newblock In \emph{European Conference on Computer Vision}, 284--303. Springer.

\bibitem[{Kim et~al.(2026{\natexlab{d}})Kim, Kim, Kang, Kim, Noh, In, Yoon, Oh, McAuley, and Park}]{kim2026token}
Kim, K.; Kim, S.; Kang, H.; Kim, J.; Noh, H.; In, Y.; Yoon, K.; Oh, J.; McAuley, J.; and Park, C. 2026{\natexlab{d}}.
\newblock Token-efficient item representation via images for {LLM} recommender systems.
\newblock In \emph{International Conference on Learning Representations}, volume 2026, 92412--92437.

\bibitem[{Kim et~al.(2025{\natexlab{b}})Kim, Yoon, In, Jeon, Moon, Kim, and Park}]{kim2025weakly}
Kim, K.; Yoon, K.; In, Y.; Jeon, J.; Moon, J.; Kim, D.; and Park, C. 2025{\natexlab{b}}.
\newblock Weakly supervised video scene graph generation via natural language supervision.
\newblock \emph{arXiv preprint arXiv:2502.15370}.

\bibitem[{Krishna et~al.(2017)Krishna, Zhu, Groth, Johnson, Hata, Kravitz, Chen, Kalantidis, Li, Shamma et~al.}]{krishna2017visual}
Krishna, R.; Zhu, Y.; Groth, O.; Johnson, J.; Hata, K.; Kravitz, J.; Chen, S.; Kalantidis, Y.; Li, L.-J.; Shamma, D.~A.; et~al. 2017.
\newblock Visual genome: Connecting language and vision using crowdsourced dense image annotations.
\newblock \emph{International journal of computer vision}, 123: 32--73.

\bibitem[{Kuhn(1955)}]{kuhn1955hungarian}
Kuhn, H.~W. 1955.
\newblock The Hungarian method for the assignment problem.
\newblock \emph{Naval research logistics quarterly}, 2(1-2): 83--97.

\bibitem[{Li et~al.(2023{\natexlab{a}})Li, Liu, Stopa, Amano, and Fu}]{li2023guided}
Li, K.; Liu, C.; Stopa, M.; Amano, J.; and Fu, Y. 2023{\natexlab{a}}.
\newblock Guided graph attention learning for video-text matching.
\newblock \emph{ACM Transactions on Multimedia Computing, Communications and Applications}, 18(2s): 1--23.

\bibitem[{Li et~al.(2023{\natexlab{b}})Li, Wang, Li, Wang, He, Wang, and Qiao}]{li2023unmasked}
Li, K.; Wang, Y.; Li, Y.; Wang, Y.; He, Y.; Wang, L.; and Qiao, Y. 2023{\natexlab{b}}.
\newblock Unmasked teacher: Towards training-efficient video foundation models.
\newblock In \emph{Proceedings of the IEEE/CVF International Conference on Computer Vision}, 19948--19960.

\bibitem[{Li et~al.(2023{\natexlab{c}})Li, Gan, Lin, Lin, Liu, Liu, and Wang}]{li2023lavender}
Li, L.; Gan, Z.; Lin, K.; Lin, C.-C.; Liu, Z.; Liu, C.; and Wang, L. 2023{\natexlab{c}}.
\newblock Lavender: Unifying video-language understanding as masked language modeling.
\newblock In \emph{Proceedings of the IEEE/CVF Conference on Computer Vision and Pattern Recognition}, 23119--23129.

\bibitem[{Li et~al.(2024)Li, Li, Liu, Ren, Liu, Gao, Sun, and Hou}]{li2024vitatecs}
Li, S.; Li, L.; Liu, Y.; Ren, S.; Liu, Y.; Gao, R.; Sun, X.; and Hou, L. 2024.
\newblock Vitatecs: A diagnostic dataset for temporal concept understanding of video-language models.
\newblock In \emph{European Conference on Computer Vision}, 331--348. Springer.

\bibitem[{Lin et~al.(2023)Lin, Ye, Zhu, Cui, Ning, Jin, and Yuan}]{lin2023video}
Lin, B.; Ye, Y.; Zhu, B.; Cui, J.; Ning, M.; Jin, P.; and Yuan, L. 2023.
\newblock Video-llava: Learning united visual representation by alignment before projection.
\newblock \emph{arXiv preprint arXiv:2311.10122}.

\bibitem[{Lin et~al.(2014)Lin, Maire, Belongie, Hays, Perona, Ramanan, Doll{\'a}r, and Zitnick}]{lin2014microsoft}
Lin, T.-Y.; Maire, M.; Belongie, S.; Hays, J.; Perona, P.; Ramanan, D.; Doll{\'a}r, P.; and Zitnick, C.~L. 2014.
\newblock Microsoft coco: Common objects in context.
\newblock In \emph{Computer vision--ECCV 2014: 13th European conference, zurich, Switzerland, September 6-12, 2014, proceedings, part v 13}, 740--755. Springer.

\bibitem[{Lin et~al.(2022)Lin, Geng, Zhang, Gao, De~Melo, Wang, Dai, Qiao, and Li}]{lin2022frozen}
Lin, Z.; Geng, S.; Zhang, R.; Gao, P.; De~Melo, G.; Wang, X.; Dai, J.; Qiao, Y.; and Li, H. 2022.
\newblock Frozen clip models are efficient video learners.
\newblock In \emph{European Conference on Computer Vision}, 388--404. Springer.

\bibitem[{Liu et~al.(2023)Liu, Li, Wu, and Lee}]{liu2023visual}
Liu, H.; Li, C.; Wu, Q.; and Lee, Y.~J. 2023.
\newblock Visual instruction tuning.
\newblock \emph{Advances in neural information processing systems}, 36: 34892--34916.

\bibitem[{Loshchilov and Hutter(2017)}]{loshchilov2017decoupled}
Loshchilov, I.; and Hutter, F. 2017.
\newblock Decoupled weight decay regularization.
\newblock \emph{arXiv preprint arXiv:1711.05101}.

\bibitem[{Luo et~al.(2021)Luo, Ji, Zhong, Chen, Lei, Duan, and Li}]{luo2021clip4clip}
Luo, H.; Ji, L.; Zhong, M.; Chen, Y.; Lei, W.; Duan, N.; and Li, T. 2021.
\newblock Clip4clip: An empirical study of clip for end to end video clip retrieval.
\newblock \emph{arXiv preprint arXiv:2104.08860}.

\bibitem[{Madasu and Lal(2024)}]{madasu2024icsvr}
Madasu, A.; and Lal, V. 2024.
\newblock ICSVR: Investigating compositional and syntactic understanding in video retrieval models.
\newblock In \emph{Proceedings of the IEEE/CVF Conference on Computer Vision and Pattern Recognition}, 1733--1743.

\bibitem[{Miech et~al.(2019)Miech, Zhukov, Alayrac, Tapaswi, Laptev, and Sivic}]{miech2019howto100m}
Miech, A.; Zhukov, D.; Alayrac, J.-B.; Tapaswi, M.; Laptev, I.; and Sivic, J. 2019.
\newblock Howto100m: Learning a text-video embedding by watching hundred million narrated video clips.
\newblock In \emph{Proceedings of the IEEE/CVF international conference on computer vision}, 2630--2640.

\bibitem[{Mishra, Saenko, and Saligrama(2025)}]{mishra2025scramble}
Mishra, S.; Saenko, K.; and Saligrama, V. 2025.
\newblock SCRAMBLe: Enhancing Multimodal LLM Compositionality with Synthetic Preference Data.
\newblock In \emph{Proceedings of the IEEE/CVF International Conference on Computer Vision}, 6233--6243.

\bibitem[{Mitra et~al.(2024)Mitra, Huang, Darrell, and Herzig}]{mitra2024compositional}
Mitra, C.; Huang, B.; Darrell, T.; and Herzig, R. 2024.
\newblock Compositional chain-of-thought prompting for large multimodal models.
\newblock In \emph{Proceedings of the IEEE/CVF Conference on Computer Vision and Pattern Recognition}, 14420--14431.

\bibitem[{Nguyen, Nguyen, and Luu(2024)}]{nguyen2024hig}
Nguyen, T.-T.; Nguyen, P.; and Luu, K. 2024.
\newblock Hig: Hierarchical interlacement graph approach to scene graph generation in video understanding.
\newblock In \emph{Proceedings of the IEEE/CVF Conference on Computer Vision and Pattern Recognition}, 18384--18394.

\bibitem[{Oord, Li, and Vinyals(2018)}]{oord2018representation}
Oord, A. v.~d.; Li, Y.; and Vinyals, O. 2018.
\newblock Representation learning with contrastive predictive coding.
\newblock \emph{arXiv preprint arXiv:1807.03748}.

\bibitem[{Qiu et~al.(2024)Qiu, Gao, Qian, Pan, Yu, Li, Wang, Tang, Zhuang, and Chua}]{qiu2024step}
Qiu, H.; Gao, M.; Qian, L.; Pan, K.; Yu, Q.; Li, J.; Wang, W.; Tang, S.; Zhuang, Y.; and Chua, T.-S. 2024.
\newblock STEP: Enhancing Video-LLMs' Compositional Reasoning by Spatio-Temporal Graph-guided Self-Training.
\newblock \emph{arXiv preprint arXiv:2412.00161}.

\bibitem[{Radford et~al.(2021)Radford, Kim, Hallacy, Ramesh, Goh, Agarwal, Sastry, Askell, Mishkin, Clark et~al.}]{radford2021learning}
Radford, A.; Kim, J.~W.; Hallacy, C.; Ramesh, A.; Goh, G.; Agarwal, S.; Sastry, G.; Askell, A.; Mishkin, P.; Clark, J.; et~al. 2021.
\newblock Learning transferable visual models from natural language supervision.
\newblock In \emph{International conference on machine learning}, 8748--8763. PmLR.

\bibitem[{Rafailov et~al.(2023)Rafailov, Sharma, Mitchell, Manning, Ermon, and Finn}]{rafailov2023direct}
Rafailov, R.; Sharma, A.; Mitchell, E.; Manning, C.~D.; Ermon, S.; and Finn, C. 2023.
\newblock Direct preference optimization: Your language model is secretly a reward model.
\newblock \emph{Advances in neural information processing systems}, 36: 53728--53741.

\bibitem[{Rasheed et~al.(2023)Rasheed, Khattak, Maaz, Khan, and Khan}]{rasheed2023fine}
Rasheed, H.; Khattak, M.~U.; Maaz, M.; Khan, S.; and Khan, F.~S. 2023.
\newblock Fine-tuned clip models are efficient video learners.
\newblock In \emph{Proceedings of the IEEE/CVF conference on computer vision and pattern recognition}, 6545--6554.

\bibitem[{Reddy et~al.(2025)Reddy, Martin, Yang, Yates, Sanders, Murray, Kriz, De~Melo, Van~Durme, and Chellappa}]{reddy2025video}
Reddy, A.; Martin, A.; Yang, E.; Yates, A.; Sanders, K.; Murray, K.; Kriz, R.; De~Melo, C.~M.; Van~Durme, B.; and Chellappa, R. 2025.
\newblock Video-colbert: Contextualized late interaction for text-to-video retrieval.
\newblock In \emph{Proceedings of the Computer Vision and Pattern Recognition Conference}, 19691--19701.

\bibitem[{Rezatofighi et~al.(2019)Rezatofighi, Tsoi, Gwak, Sadeghian, Reid, and Savarese}]{rezatofighi2019generalized}
Rezatofighi, H.; Tsoi, N.; Gwak, J.; Sadeghian, A.; Reid, I.; and Savarese, S. 2019.
\newblock Generalized intersection over union: A metric and a loss for bounding box regression.
\newblock In \emph{Proceedings of the IEEE/CVF conference on computer vision and pattern recognition}, 658--666.

\bibitem[{Sahin et~al.(2024)Sahin, Li, Khan, Cremers, and Tresp}]{sahin2024enhancing}
Sahin, U.; Li, H.; Khan, Q.; Cremers, D.; and Tresp, V. 2024.
\newblock Enhancing multimodal compositional reasoning of visual language models with generative negative mining.
\newblock In \emph{Proceedings of the IEEE/CVF Winter Conference on Applications of Computer Vision}, 5563--5573.

\bibitem[{Saravanan et~al.(2025)Saravanan, Gupta, Singh, Khan, Gandhi, and Tapaswi}]{saravanan2025}
Saravanan, D.; Gupta, V.; Singh, D.; Khan, Z.; Gandhi, V.; and Tapaswi, M. 2025.
\newblock VELOCITI: Benchmarking Video-Language Compositional Reasoning with Strict Entailment.
\newblock arXiv:2406.10889.

\bibitem[{Shang et~al.(2019)Shang, Di, Xiao, Cao, Yang, and Chua}]{shang2019annotating}
Shang, X.; Di, D.; Xiao, J.; Cao, Y.; Yang, X.; and Chua, T.-S. 2019.
\newblock Annotating objects and relations in user-generated videos.
\newblock In \emph{Proceedings of the 2019 on International Conference on Multimedia Retrieval}, 279--287.

\bibitem[{Shang et~al.(2017)Shang, Ren, Guo, Zhang, and Chua}]{shang2017video}
Shang, X.; Ren, T.; Guo, J.; Zhang, H.; and Chua, T.-S. 2017.
\newblock Video visual relation detection.
\newblock In \emph{Proceedings of the 25th ACM international conference on Multimedia}, 1300--1308.

\bibitem[{Wang et~al.(2020)Wang, Sun, Kortylewski, and Yuille}]{wang2020robustobjectdetectionocclusion}
Wang, A.; Sun, Y.; Kortylewski, A.; and Yuille, A. 2020.
\newblock Robust Object Detection under Occlusion with Context-Aware CompositionalNets.
\newblock arXiv:2005.11643.

\bibitem[{Wang et~al.(2022{\natexlab{a}})Wang, Chen, Wu, Luo, Zhou, Zhao, Xie, Liu, Jiang, and Yuan}]{wang2022omnivl}
Wang, J.; Chen, D.; Wu, Z.; Luo, C.; Zhou, L.; Zhao, Y.; Xie, Y.; Liu, C.; Jiang, Y.-G.; and Yuan, L. 2022{\natexlab{a}}.
\newblock Omnivl: One foundation model for image-language and video-language tasks.
\newblock \emph{Advances in neural information processing systems}, 35: 5696--5710.

\bibitem[{Wang et~al.(2023{\natexlab{a}})Wang, Huang, Zhao, Tong, He, Wang, Wang, and Qiao}]{wang2023videomae}
Wang, L.; Huang, B.; Zhao, Z.; Tong, Z.; He, Y.; Wang, Y.; Wang, Y.; and Qiao, Y. 2023{\natexlab{a}}.
\newblock Videomae v2: Scaling video masked autoencoders with dual masking.
\newblock In \emph{Proceedings of the IEEE/CVF conference on computer vision and pattern recognition}, 14549--14560.

\bibitem[{Wang et~al.(2019)Wang, Wu, Chen, Li, Wang, and Wang}]{wang2019vatex}
Wang, X.; Wu, J.; Chen, J.; Li, L.; Wang, Y.-F.; and Wang, W.~Y. 2019.
\newblock Vatex: A large-scale, high-quality multilingual dataset for video-and-language research.
\newblock In \emph{Proceedings of the IEEE/CVF international conference on computer vision}, 4581--4591.

\bibitem[{Wang et~al.(2023{\natexlab{b}})Wang, He, Li, Li, Yu, Ma, Li, Chen, Chen, Wang et~al.}]{wang2023internvid}
Wang, Y.; He, Y.; Li, Y.; Li, K.; Yu, J.; Ma, X.; Li, X.; Chen, G.; Chen, X.; Wang, Y.; et~al. 2023{\natexlab{b}}.
\newblock Internvid: A large-scale video-text dataset for multimodal understanding and generation.
\newblock \emph{arXiv preprint arXiv:2307.06942}.

\bibitem[{Wang et~al.(2024)Wang, Li, Li, Yu, He, Chen, Pei, Zheng, Wang, Shi et~al.}]{wang2024internvideo2}
Wang, Y.; Li, K.; Li, X.; Yu, J.; He, Y.; Chen, G.; Pei, B.; Zheng, R.; Wang, Z.; Shi, Y.; et~al. 2024.
\newblock Internvideo2: Scaling foundation models for multimodal video understanding.
\newblock In \emph{European Conference on Computer Vision}, 396--416. Springer.

\bibitem[{Wang et~al.(2022{\natexlab{b}})Wang, Li, Li, He, Huang, Zhao, Zhang, Xu, Liu, Wang et~al.}]{wang2022internvideo}
Wang, Y.; Li, K.; Li, Y.; He, Y.; Huang, B.; Zhao, Z.; Zhang, H.; Xu, J.; Liu, Y.; Wang, Z.; et~al. 2022{\natexlab{b}}.
\newblock Internvideo: General video foundation models via generative and discriminative learning.
\newblock \emph{arXiv preprint arXiv:2212.03191}.

\bibitem[{Wu et~al.(2024{\natexlab{a}})Wu, Yu, Chen, Tenenbaum, and Gan}]{wu2024star}
Wu, B.; Yu, S.; Chen, Z.; Tenenbaum, J.~B.; and Gan, C. 2024{\natexlab{a}}.
\newblock Star: A benchmark for situated reasoning in real-world videos.
\newblock \emph{arXiv preprint arXiv:2405.09711}.

\bibitem[{Wu et~al.(2024{\natexlab{b}})Wu, Wang, Yang, Gan, Liu, Yuan, and Wang}]{wu2024grit}
Wu, J.; Wang, J.; Yang, Z.; Gan, Z.; Liu, Z.; Yuan, J.; and Wang, L. 2024{\natexlab{b}}.
\newblock Grit: A generative region-to-text transformer for object understanding.
\newblock In \emph{European Conference on Computer Vision}, 207--224. Springer.

\bibitem[{Xiao et~al.(2021)Xiao, Shang, Yao, and Chua}]{xiao2021next}
Xiao, J.; Shang, X.; Yao, A.; and Chua, T.-S. 2021.
\newblock Next-qa: Next phase of question-answering to explaining temporal actions.
\newblock In \emph{Proceedings of the IEEE/CVF conference on computer vision and pattern recognition}, 9777--9786.

\bibitem[{Xu et~al.(2021)Xu, Ghosh, Huang, Okhonko, Aghajanyan, Metze, Zettlemoyer, and Feichtenhofer}]{xu2021videoclip}
Xu, H.; Ghosh, G.; Huang, P.-Y.; Okhonko, D.; Aghajanyan, A.; Metze, F.; Zettlemoyer, L.; and Feichtenhofer, C. 2021.
\newblock Videoclip: Contrastive pre-training for zero-shot video-text understanding.
\newblock \emph{arXiv preprint arXiv:2109.14084}.

\bibitem[{Xu et~al.(2016)Xu, Mei, Yao, and Rui}]{xu2016msr}
Xu, J.; Mei, T.; Yao, T.; and Rui, Y. 2016.
\newblock Msr-vtt: A large video description dataset for bridging video and language.
\newblock In \emph{Proceedings of the IEEE conference on computer vision and pattern recognition}, 5288--5296.

\bibitem[{Xu et~al.(2024)Xu, Zhao, Zhou, Lin, Ng, and Feng}]{xu2024pllava}
Xu, L.; Zhao, Y.; Zhou, D.; Lin, Z.; Ng, S.~K.; and Feng, J. 2024.
\newblock Pllava: Parameter-free llava extension from images to videos for video dense captioning.
\newblock \emph{arXiv preprint arXiv:2404.16994}.

\bibitem[{Xue et~al.(2022{\natexlab{a}})Xue, Hang, Zeng, Sun, Liu, Yang, Fu, and Guo}]{xue2022advancing}
Xue, H.; Hang, T.; Zeng, Y.; Sun, Y.; Liu, B.; Yang, H.; Fu, J.; and Guo, B. 2022{\natexlab{a}}.
\newblock Advancing high-resolution video-language representation with large-scale video transcriptions.
\newblock In \emph{Proceedings of the IEEE/CVF Conference on Computer Vision and Pattern Recognition}, 5036--5045.

\bibitem[{Xue et~al.(2022{\natexlab{b}})Xue, Sun, Liu, Fu, Song, Li, and Luo}]{xue2022clip}
Xue, H.; Sun, Y.; Liu, B.; Fu, J.; Song, R.; Li, H.; and Luo, J. 2022{\natexlab{b}}.
\newblock Clip-vip: Adapting pre-trained image-text model to video-language representation alignment.
\newblock \emph{arXiv preprint arXiv:2209.06430}.

\bibitem[{Yang et~al.(2025)Yang, Jia, Dai, Guo, and Wang}]{yang2025mobileviclip}
Yang, M.; Jia, Z.; Dai, Z.; Guo, S.; and Wang, L. 2025.
\newblock Mobileviclip: An efficient video-text model for mobile devices.
\newblock In \emph{Proceedings of the IEEE/CVF International Conference on Computer Vision}, 20824--20835.

\bibitem[{Ye et~al.(2023)Ye, Xu, Xu, Ye, Yan, Zhou, Wang, Hu, Shi, Shi et~al.}]{ye2023mplug}
Ye, Q.; Xu, H.; Xu, G.; Ye, J.; Yan, M.; Zhou, Y.; Wang, J.; Hu, A.; Shi, P.; Shi, Y.; et~al. 2023.
\newblock mplug-owl: Modularization empowers large language models with multimodality.
\newblock \emph{arXiv preprint arXiv:2304.14178}.

\bibitem[{Yuan et~al.(2022)Yuan, Jiang, Albanie, Feng, Huang, Ni, and Tang}]{yuan2022rlip}
Yuan, H.; Jiang, J.; Albanie, S.; Feng, T.; Huang, Z.; Ni, D.; and Tang, M. 2022.
\newblock Rlip: Relational language-image pre-training for human-object interaction detection.
\newblock \emph{Advances in Neural Information Processing Systems}, 35: 37416--37431.

\bibitem[{Yuksekgonul et~al.(2022)Yuksekgonul, Bianchi, Kalluri, Jurafsky, and Zou}]{yuksekgonul2022and}
Yuksekgonul, M.; Bianchi, F.; Kalluri, P.; Jurafsky, D.; and Zou, J. 2022.
\newblock When and why vision-language models behave like bags-of-words, and what to do about it?
\newblock \emph{arXiv preprint arXiv:2210.01936}.

\bibitem[{Zellers et~al.(2021)Zellers, Lu, Hessel, Yu, Park, Cao, Farhadi, and Choi}]{zellers2021merlot}
Zellers, R.; Lu, X.; Hessel, J.; Yu, Y.; Park, J.~S.; Cao, J.; Farhadi, A.; and Choi, Y. 2021.
\newblock Merlot: Multimodal neural script knowledge models.
\newblock \emph{Advances in neural information processing systems}, 34: 23634--23651.

\bibitem[{Zhang, Awal, and Agrawal(2024)}]{zhang2024contrasting}
Zhang, L.; Awal, R.; and Agrawal, A. 2024.
\newblock Contrasting intra-modal and ranking cross-modal hard negatives to enhance visio-linguistic compositional understanding.
\newblock In \emph{Proceedings of the IEEE/CVF Conference on Computer Vision and Pattern Recognition}, 13774--13784.

\bibitem[{Zhang et~al.(2025)Zhang, Sun, Chen, Xiao, Shao, Zhang, Liu, Chen, and Luo}]{zhang2025gpt4roiinstructiontuninglarge}
Zhang, S.; Sun, P.; Chen, S.; Xiao, M.; Shao, W.; Zhang, W.; Liu, Y.; Chen, K.; and Luo, P. 2025.
\newblock GPT4RoI: Instruction Tuning Large Language Model on Region-of-Interest.
\newblock arXiv:2307.03601.

\bibitem[{Zhao et~al.(2024)Zhao, Gundavarapu, Yuan, Zhou, Yan, Sun, Friedman, Qian, Weyand, Zhao et~al.}]{zhao2024videoprism}
Zhao, L.; Gundavarapu, N.~B.; Yuan, L.; Zhou, H.; Yan, S.; Sun, J.~J.; Friedman, L.; Qian, R.; Weyand, T.; Zhao, Y.; et~al. 2024.
\newblock Videoprism: A foundational visual encoder for video understanding.
\newblock \emph{arXiv preprint arXiv:2402.13217}.

\bibitem[{Zhu et~al.(2023)Zhu, Chen, Shen, Li, and Elhoseiny}]{zhu2023minigpt}
Zhu, D.; Chen, J.; Shen, X.; Li, X.; and Elhoseiny, M. 2023.
\newblock Minigpt-4: Enhancing vision-language understanding with advanced large language models.
\newblock \emph{arXiv preprint arXiv:2304.10592}.

\end{thebibliography}

\clearpage
\normalsize
\appendix

\begin{figure*}[t]
\centering
\vspace{-2.3ex}
    \centering
    \includegraphics[width=0.92\linewidth]{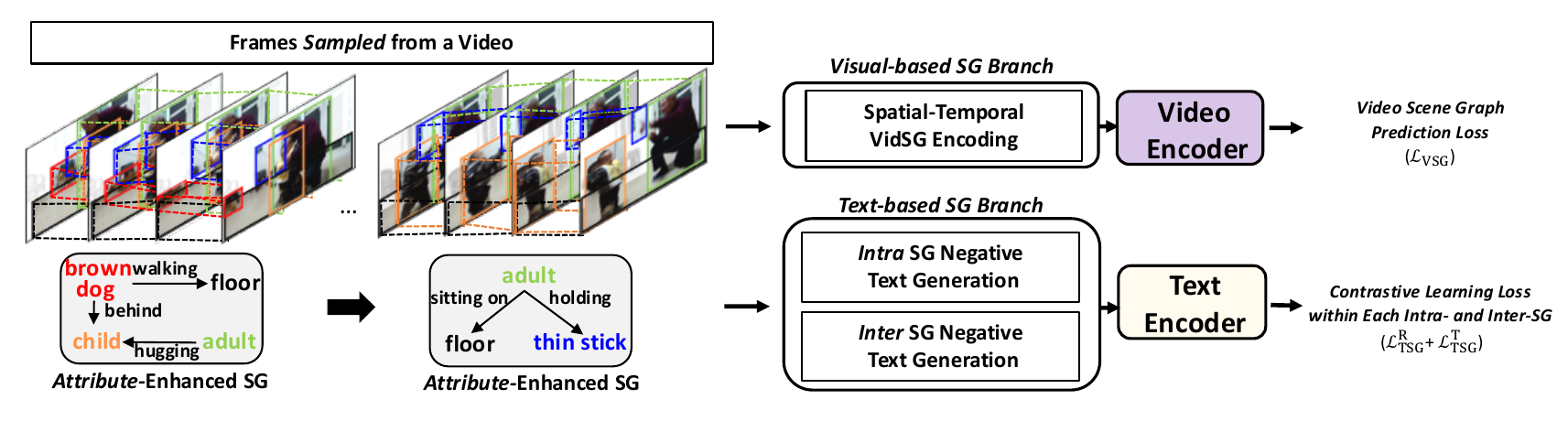}
    \vspace{-2.3ex}
    \caption{Overview of~\proposed{}.}
    \label{app_fig:high_level}
    \vspace{-2ex}
\end{figure*}

\section{Additional Related Work}
\label{app_sec:related_work}

\smallskip
\noindent \textbf{Scene Graphs for ViFMs.}
Structured graph representations have been used in the ViFM
literature predominantly to improve \emph{retrieval and matching}. HCGC~\cite{jin2021hierarchical} enforces hierarchical cross-modal consistency between a
video graph and a text graph, and GGAL~\cite{li2023guided} applies guided
graph attention to align video and sentence graphs; both optimize
conventional retrieval objectives. Action Genome~\cite{ji2019action}
contributes a spatio-temporal scene graph dataset together with an
annotation framework and demonstrates its utility for action recognition,
but does not propose a method for improving compositional reasoning in
ViFMs. Closer in spirit, event-graph-guided Video QA models~\cite{bai2024event} construct event graphs to support compositional spatio-temporal
reasoning, but they are task-specific QA architectures that \emph{require}
graph structures as input at inference time.

\proposed{} differs along three axes. \emph{Objective}: we target the
compositional reasoning ability of general-purpose contrastive ViFMs,
measured by entailment-style benchmarks (VELOCITI, VideoCon), rather than
retrieval accuracy or accuracy on a single QA task. \emph{What is modeled}:
prior graph-based methods treat each graph in isolation, whereas our
Inter-SG negative generation and VidSG-based frame sampling explicitly model
the \emph{temporal ordering among multiple scene graphs}, which is precisely
where existing ViFMs fail most severely (the Chrono in Table 1 of the main paper).
\emph{Deployment}: SGCR-Vid consumes scene graphs only as training-time
supervision and requires no graph annotation at inference (Section 4.4),
so it applies unchanged to standard zero-shot evaluation protocols.

\section{\proposed{}}

\subsection{Overview of~\proposed{}}
\label{app_sec:high_level}

To facilitate understanding of~\proposed{}, we present an overview of the framework in Figure~\ref{app_fig:high_level}. 

\subsection{Detailed Explanation of Attribute-level Enhancement}
\label{app_sec:attribute_level}
In this section, we provide a detailed explanation of the Attribute-level Enhancement described in Section 4.2 of the main paper. For each frame's ground-truth bounding boxes, we use the GRiT \cite{wu2024grit} region-to-caption generator to obtain descriptive captions and process these captions using the SpaCy \cite{honnibal2020spacy} toolkit to extract object attributes.
However, we observe that 
attributes of the same object, extracted from different frames,
often vary due to noise or inconsistencies in the captions generated by the region-to-caption generator. To mitigate this, we apply a majority voting scheme over the attributes of the same object across different frames,
ensuring greater consistency.
Although more advanced strategies—such as using multimodal large language models~\cite{liu2023visual,zhu2023minigpt}—could potentially yield richer attributes, they are computationally intensive and impractical for processing the large number of bounding boxes present across video frames. Hence, we adopt the proposed approach to balance effectiveness and efficiency.

\subsection{Prompt for Attribute and Predicate Negatives}
\label{app_sec:prompt_negative}
\noindent \textbf{Extraction of Negative Attributes. }
In the Intra-SG Negative Sample Generation of the TSG branch (Section 4.2 of the main paper), we obtain obvious negative attributes of objects using an LLM~\cite{hurst2024gpt}. Furthermore, to ensure clarity, we exclude ambiguous or abstract attributes (e.g., serious, handmade) that are difficult to infer from the visual scene. This leads us to manually define criteria across three categories (i.e., color, size, and position)  and extract only the attributes belonging to these categories. For this purpose, we craft a prompt, into which the attribute of our interest is inserted at \{\text{QUERY}\}. The full prompt is as follows:
\rule{\linewidth}{0.4pt}
\textit{Your task is to generate a list of negation attributes for a given attribute associated with an object. The input attribute must belong to one of the following categories: color, size, or position. If it does not belong to any of these categories, return an empty list. Furthermore, ensure that all negations you provide come strictly from the same category as the given attribute. For example, if the input attribute is related to position, the negations should only include other position-related attributes.\\
Input: black \\
Output: ['red', 'white', 'green', 'purple', 'yellow', 'blue', 'bright', 'violet', 'pink', 'navy', 'gold', 'beige', 'bronze', 'orange', 'brown'] \\
Input: white \\
Output: ['red', 'green', 'purple', 'yellow', 'blue', 'gray', 'dark', 'violet', 'pink', 'navy', 'gold', 'beige', 'bronze', 'orange', 'black', 'brown’, 'silver’] \\
Input: first \\
Output: [] \\
Input: huge \\
Output: ['small', 'tiny', 'little', 'minor', 'compact', 'modest'] \\
Input: extended \\
Output: [] \\
Input: plastic \\
Output: [] \\
Input: front \\
Output: ['back', 'rear', 'backside', 'behind'] \\
Input: wild \\
Output: [] \\
Input:} \text\{QUERY\} \\
\textit{Output:}\\
\rule{\linewidth}{0.4pt}

\noindent \textbf{Extraction of Negative Predicates. }
Similarly, to obtain obvious negative predicates, we craft a prompt where the predicate of our interest is inserted into \{QUERY\}. The complete prompt is provided below. \\
\rule{\linewidth}{0.4pt}
\textit{Your task is to generate a list of negation predicates for a given predicate. Make sure that each negation predicate represents an obvious negation of the given predicate, meaning that it is impossible for both to occur in the visual scene.} \\
\textit{Input: sit above\\
Output: sit below, sit beneath, sit under, stand \\
Input: open \\
Output: close, shut, seal, lock, fasten \\
Input: walk right \\
Output: walk left, move left, shift left \\
Input: hold \\
Output: release, drop, push away, put down, not hold \\
Input: shout at \\
Output: whisper to, speak softly to, is silent towards \\
Input: get off \\
Output: get on, stay on \\
Input: chase \\
Output: evade, flee from, run away from \\
Input: drive \\
Output: walk, stop, park, halt \\
Input: jump left \\
Output: jump right, move right, jump back \\
Input: creep beneath \\
Output: creep above, stay above, creep on \\
Input:} \{QUERY\} \\
\textit{Output: } \\
\rule{\linewidth}{0.4pt}

For both the generated negative attributes and predicates, we manually verified their validity to ensure they were clear and accurate. 

\subsection{Loss Function for the TSG branch}
\label{app_sec:objective_tsg}
In Section 4.2 of the main paper, we apply contrastive learning~\cite{oord2018representation} in the Intra-SG Negative Sample Generation, using one positive sample ($\mathit{G_{O}^{Text}}$) and three negative samples in terms of attribute ($\mathit{\tilde{G}_{O}^{A}}$), predicate ($\mathit{\tilde{G}_{O}^{P}}$), and active-passive ($\mathit{\tilde{G}_{O}^{AP}}$), to enable fine-grained semantic understanding of each concept. The loss function used~\cite{herzig2023incorporating} is defined as follows:
\begin{equation}
\scriptsize
\mathcal{L}^{\mathrm{R}}_{\mathrm{TSG}} = -\log
\frac{\exp\!\big(v^{\top} f(G^{Text}_{O}) / \tau\big)}
     {\exp\!\big(v^{\top} f(G^{Text}_{O}) / \tau\big)
      + \sum_{j \in \{A, P, AP\}} \exp\!\big(v^{\top} f(\tilde{G}^{j}_{O}) / \tau\big)}
\label{eqn:cl_loss}
\end{equation}

\subsection{Template of Temporal Relationships}
\label{app_sec:template_temporal}
In Section 4.2 of the main paper, for Inter-SG Negative Sample Generation, we designed seven templates to enable ViFMs to capture the temporal relationship between the two SGs, $\mathit{G_{F}^{Text}}$ and $\mathit{G_{B}^{Text}}$. The complete set of templates is described below: \\
\rule{\linewidth}{0.4pt}
1. \textit{$G_{F}^{Text}$ before $G_{B}^{Text}$}.\\
2. \textit{$G_{B}^{Text}$ after $G_{F}^{Text}$}.\\
3. \textit{First \textit{$G_{F}^{Text}$, then $G_{B}^{Text}$}}.\\
4. \textit{After \textit{$G_{F}^{Text}$, $G_{B}^{Text}$}}.\\
5. \textit{\textit{$G_{F}^{Text}$, and then $G_{B}^{Text}$}}.\\
6. \textit{Once \textit{$G_{F}^{Text}$, $G_{B}^{Text}$}}.\\
7. \textit{Before \textit{$G_{B}^{Text}$, $G_{F}^{Text}$}}.\\
\rule{\linewidth}{0.4pt}

\subsection{Further Explanation of the VSG branch}
\label{app_sec:loss_vsg}
In this section, we provide a detailed explanation of the Hungarian matching algorithm~\cite{kuhn1955hungarian} used to match the ground-truth (GT) triplets and $\mathit{\bar{Z}_{SG}^t}$, as well as the loss function for the VSG branch. Specifically,
we define the {cost for optimal assignment between two bipartite groups (i.e., GT triplets and $\mathit{\bar{Z}_{SG}^t}$)}
as the sum of the subject, object and predicate class similarity of $\mathit{\bar{Z}^{t}_{SG}}$ with respective to their GT classes, along with the GIoU~\cite{rezatofighi2019generalized} and L1 loss between the predicted and GT bounding boxes. 
After applying the Hungarian algorithm to each frame, each GT triplet in $\mathit{t}$-th frame is assigned to the $\mathit{\bar{Z}_{SG}^t}$, and SG tokens that do not correspond to any triplet are padded. Finally, the SG loss is computed as follows:
\begin{equation}
\mathcal{L}_{\text{VSG}}=\lambda_1 (\mathcal{L}_{s}+\mathcal{L}_{o}+\mathcal{L}_{r})+\lambda_2 \mathcal{L}_{l1}+\lambda_3 \mathcal{L}_{GIoU},
\end{equation}
where $\mathcal{L}_{l1}$, $\mathcal{L}_{GIoU}$, $\mathcal{L}_{s}$, $\mathcal{L}_{o}$, and $\mathcal{L}_{r}$ denote the L1 loss, GIoU~\cite{rezatofighi2019generalized} loss, cross-entropy (CE) loss for subject and object classes, and CE loss for predicate classes, respectively. The $\lambda$ terms are the weights for each loss component. Following~\cite{herzig2023incorporating}, we set $\lambda_1$, and $\lambda_2$, $\lambda_3$ to 1/3, 5.0, and 2.0, respectively.

\section{Experiments}

\textcolor{black}{
\subsection{Exploration of Open-Vocabulary Functionality}
\label{app_sec:open_voca}
In Section 4.3 of the main paper, we design the VSG branch to support open-vocabulary functionality, enabling generalization across a wide range of classes. To validate its effectiveness, we conduct an additional experiment where we replace the open-vocabulary setup with a fixed classifier for entities and predicates, thereby obtaining the likelihoods of entity and predicate classes. As shown in Table~\ref{app_tab:open_vocab_results}, the performance of \proposed{} drops significantly when using the fixed classifier compared to the open-vocabulary setting. This performance gap highlights the importance of the open-vocabulary functionality for achieving broad generalization and demonstrates the effectiveness of our VSG branch design.}

\begin{table}[t]
\centering
\small
\resizebox{0.95\linewidth}{!}{
\begin{tabular}{l|ccc|ccc|c|c}
\toprule
\multirow{2}{*}{\hspace{13ex}\textbf{Method}}&
\multicolumn{3}{c|}{\textbf{Agent Test}} &
\multicolumn{3}{c|}{\textbf{Action Test}} &
\multirow{2}{*}{\textbf{Chrono}} &
\multirow{2}{*}{\textbf{Avg.}} \\[-2pt] 
& Iden & Bind & Coref & Adv & Bind & Modif & & \\
\midrule \midrule
InternVideo2 & 80.7 & 52.4 & 53.6 & 61.8 & 55.4 & 58.8 & 53.3 & 59.4 \\ \midrule
+SGCR-Vid w/ Fixed Classifier & 75.4 & 49.6 & 54.9 & 70.8 & 54.9 & 58.6 & 55.8 & 60.0 \\
+SGCR-Vid w/ Open-Vocabulary & \textbf{82.1} & \textbf{54.4} & \textbf{56.2} & \textbf{74.8} & \textbf{58.0} & \textbf{62.6} & \textbf{57.9} & \textbf{63.7} \\
\bottomrule
\end{tabular}
}
\vspace{-1ex}
\caption{Performance comparison for open-vocabulary functionality.}
\label{app_tab:open_vocab_results}
\end{table}

\subsection{Details of Dataset}
\label{app_sec:dataset}
In this section, we describe the training and evaluation datasets in detail.

\noindent \textbf{Training. } We use the combination of two VidSG datasets: VidVRD~\cite{shang2017video} and VidOR~\cite{shang2019annotating}. 
VidVRD consists of 1K videos with an average of 10.1 triplets per frame. It includes 35 entity class labels and 132 predicate labels. VidOR consists of 8K videos with an average of 10.4 triplets per frame. It contains 80 entity class labels and 50 predicate labels. The combination of the two datasets provides a total of 9K videos, with 95 entity labels and 167 predicate labels.  Considering their dense triplet annotations and broad range of entity and predicate labels, this combined dataset is used as a small yet high-quality data. 
It is important to note that, given that 32K video-text pair samples (i.e., InternVid~\cite{wang2023internvid}) are used, we use a total of 41K, which is less than 0.5\% of the data used during pretraining of ViCLIP and InternVideo2. 

\smallskip
\noindent \textbf{Evaluation.}
For the \textbf{VELOCITI}~\cite{saravanan2025} dataset, three concepts—\textit{agent}, \textit{action}, and \textit{event chronology}—are defined to evaluate different aspects of model understanding. The \textit{agent} concept evaluates the ViFM's ability to distinguish the entities within a video, and is further categorized into three subtypes: Identification (Iden), Binding (Bind), and Co-reference (Coref). For the Iden subtype, negative captions are curated by randomly replacing the original entity with another. On the other hand, the Bind subtype replaces the entity with another one appearing in the same video, making it more challenging due to the increased contextual similarity. The Coref subtype evaluates the model's ability to identify entities through referential expressions (e.g., The person who is greeting a man wearing a black hat). 
The \textit{action} concept focuses on recognizing the action that unfolds over time, and is divided into three subtypes: Adversarial (Adv), Binding (Bind), and Modifier (Modif). In the Adv subtype, the action in the positive caption is replaced with another that does not appear in the video. In the Bind subtype, the action is replaced with a different action that occurs within the same video. The Modif subtype alters the action modifier in the positive caption with another plausible, but incorrect, modifier. \textit{Event chronology} (chron) evaluates the temporal relationships of events.  
For the \textbf{VideoCon}~\cite{bansal2024videocon} dataset, human-generated negative captions are curated by perturbing one or more of the entities, actions, or temporal relationships, and organizing them into a single set. Following the split proposed in~\cite{bansal2024videocon}, we use a subset of temporally-challenging 290 samples, selected from a total of 570. 

\subsection{Additional Implementation Details}
\label{app_sec:implementation}
For ViCLIP, we follow its pretraining configuration, sampling 8 frames ($\mathit{T'}$=8), each with 196 patch tokens ($\mathit{M}$=196) and a feature dimension of 768 ($\mathit{d_p}$=768). The hyperparameters are set to use 12 SG tokens ($\mathit{S'}$=12), $\alpha=0.1$, and a training batch size of 128. Likewise, for InternVideo2, we adopt its pretraining configuration, sampling 4 frames, each with 256 patch tokens and a feature dimension of 1,408. Due to its large model size of 1B parameters, we use a smaller batch size of 18, with hyperparameters set to 24 SG tokens and $\alpha=1.0$. We search the hyperparameter space with $S'\in \{8, 12, 16, 24\}$, and $\alpha \in \{0.1, 0.5, 1.0\}$. For ViCLIP, a training batch consists of video-text pairs and VidSG data in an 8:2 ratio, while for InternVideo2, the ratio is 6:4. 
Regarding the LoRA configuration, the rank is set to 8, and the dropout rate is 0.05. Both models are optimized using AdamW~\cite{loshchilov2017decoupled} with a learning rate of 2e-7, a cosine learning rate scheduler, and a weight decay of 0.2. Training was conducted for 10 epochs on a NVIDIA GeForce A6000 48GB GPU, using PyTorch 2.1.1 and CUDA 12.1. Moreover, the LoRA adapters are merged into the
backbone at inference time, introducing no additional cost.

\smallskip
\noindent\textbf{Cost of \proposed{}.}
As described in Section 4.3 of the main paper, since \proposed{} introduces additional modules into the video encoder, we
analyze its computational cost based on InternVideo2. Specifically, the SG
tokens and the Spatio-Temporal Encoder together increase the number of
parameters by approximately 4\%, as these modules
operate solely on the small set of SG tokens, while the LoRA
adapters are merged into the backbone at inference time, introducing no
additional cost. In terms of inference latency, processing a batch of 32
samples takes 22.3 seconds for the backbone and 25.4 seconds for
\proposed{} on a single NVIDIA A6000 48GB GPU. Moreover, training on the 41K
dataset for 10 epochs requires only 11.5 GPU-hours on the same device, since
\proposed{} leverages an extremely small-scale dataset. We argue that such a
modest cost is well justified by the substantial gain in compositional
reasoning (i.e., +4.3 on VELOCITI), which is the primary goal of our work.

\subsection{Baselines}
\label{app_sec:baseline}
We include seven baselines to compare with \proposed{}. \textbf{1) CLIP}~\cite{radford2021learning} is an image-based vision-language model trained on 400M image-text pairs. To apply this model to video, following VELOCITI \cite{saravanan2025}, we average the visual embeddings of sampled frames to obtain the video embedding $\textbf{v}$. \textbf{2) NegCLIP}~\cite{yuksekgonul2022and} is a CLIP variant fine-tuned to enhance compositional reasoning capabilities using negative captions generated from the COCO \cite{lin2014microsoft} dataset with 2.9M samples. Similar to CLIP, it averages the sampled frame embeddings for $\mathbf{v}$. \textbf{3) Owl-Con} \cite{bansal2024videocon} is a Multimodal Large Language Model~\cite{ye2023mplug} fine-tuned using negative captions generated by an LLM~\cite{anil2023palm} from video-caption pair datasets (i.e., MSR-VTT~\cite{xu2016msr}, VaTeX~\cite{wang2019vatex}, and TEMPO~\cite{hendricks2018localizing}) totaling 165K samples. \textbf{4) ViFi-CLIP}~\cite{rasheed2023fine} is a video-adapted version of CLIP, fine-tuned on the Kinetics-400~\cite{kay2017kinetics} dataset with 400K samples to capture temporal and contextual information in videos. \textbf{5) CLIP-ViP}~\cite{xue2022clip} enhances CLIP for video tasks by introducing learnable visual proxy prompt tokens that capture temporal information, trained on the HD-VILA-100M~\cite{xue2022advancing} dataset with 100M samples. \textbf{6) ViCLIP}~\cite{wang2023internvid} fine-tunes the CLIP model using the proposed video-text pair dataset, InternVid, with 200M samples. \textbf{7) InternVideo2}~\cite{wang2024internvideo2} is a large-scale video-language model whose video encoder is distilled from video expert models~\cite{chen2024internvl,wang2023videomae} and trained on collected web-scale data (e.g., WebVid~\cite{bain2021frozen} and InternVid~\cite{wang2023internvid}) totaling 400M samples. Furthermore, we add two state-of-the-art ViFMs, Video-ColBERT~\cite{reddy2025video} and MobileViCLIP~\cite{yang2025mobileviclip}.

\subsection{On the Performance Drop in Agent Coref}
\label{app_sec:discuss_coref}
In Table 1 of the main paper, we observe a slight performance drop in Agent Coref for $\text{ViCLIP}_{\tiny 10M}$+\proposed{}. According to VELOCITI, Agent Coref is the most challenging subcategory, requiring multi-step reasoning, which underscores the importance of high reasoning capabilities in the ViFM's text encoder. In this vein, ViCLIP, with its 12-layer text encoder (i.e., small model size), struggles to deliver such reasoning ability, thereby dropping the performance despite the utilization of rich relational information. In comparison, $\text{InternVideo2}_{\tiny 26M}$ increases the improvement in Agent Coref, likely due to its 24-layer text encoder (i.e., large model size), which enables more complex reasoning and synergizes with rich relational information.

\begin{table}[h]
\centering
\resizebox{.99\linewidth}{!}{
\begin{tabular}{l c c c c c c c|c}
\toprule
\multirow{2}{*}{\textbf{Model}} & \multicolumn{3}{c}{\textbf{Agent Test}} & \multicolumn{3}{c}{\textbf{Action Test}} & \multirow{2}{*}{\textbf{Chrono}} & \multirow{2}{*}{\textbf{Avg.}} \\
\cmidrule(lr){2-4} \cmidrule(lr){5-7}
 & \textbf{Iden} & \textbf{Bind} & \textbf{Coref} & \textbf{Adv} & \textbf{Bind} & \textbf{Modif} & & \\
\midrule
ViCLIP$_{200M}$ & 83.0 & 55.7 & 52.9 & 59.4 & \textbf{59.4} & 58.8 & 53.3 & 60.3 \\
\; +SGCR-Vid & \textbf{83.8} & \textbf{56.3} & \textbf{55.0} & \textbf{63.4} & 56.3 & \textbf{63.4} & \textbf{53.5} & \textbf{61.7} \\
\bottomrule
\end{tabular}
}
\vspace{-1.0ex}
\caption{Performance using $\text{ViCLIP}_{200M}$.}
\label{tab:viclip_200M}
\end{table}

\subsection{Generalization to a Larger-Scale Backbone}
\label{app_sec:other_backbone}
Our main experiments adopt $\text{ViCLIP}_{{10M}}$ and
$\text{InternVideo2}_{{26M}}$ as representative backbones, since
the central claim of this work is that compositional reasoning can be
enhanced with a small amount of structured data, independent of the
pretraining scale of the underlying ViFM. To verify that this claim
holds even for a backbone pretrained at a substantially larger scale,
we additionally apply~\proposed{} to $\text{ViCLIP}_{{200M}}$,
which is pretrained on $20\times$ more video--text pairs than
$\text{ViCLIP}_{10M}$. As shown in Table~\ref{tab:viclip_200M}, \proposed{} improves the average performance from $60.3$ to $61.7$, while using structured
supervision amounting to less than $0.02\%$ of the backbone's pretraining
data. 
Overall, these results confirm that~\proposed{} generalizes across
pretraining scales and is not tied to a particular backbone.

\begin{table}[t]
\centering
\resizebox{0.95\linewidth}{!}{
\begin{tabular}{l|ccc}
\toprule
\textbf{Model} & \textbf{NextQA} & \textbf{STAR (Sequence)} & \textbf{STAR (Interaction)} \\
\midrule \midrule
InternVideo2 & 50.86 & 40.55 & 49.29 \\
InternVideo2 +~\proposed{} & \textbf{51.98} & \textbf{43.04} & \textbf{53.39} \\
\bottomrule
\end{tabular}
}
\vspace{-1ex}
\caption{Performance comparison on video QA task.}
\label{app_tab:nextqa_star}
\end{table}

\subsection{Additional Downstream Task: Video QA}
\label{app_sec:downstream}
In Section 5.3 of the main paper, we evaluate \proposed{} on standard downstream tasks such as video-text retrieval and action recognition. Beyond these simpler tasks, we extend our experiments to a more challenging downstream task—video question answering (Video QA) to explore the benefits of enhanced compositional reasoning. Specifically, we conduct experiments on two widely used multiple-choice Video QA benchmarks, NextQA~\cite{xiao2021next} and STAR~\cite{wu2024star}, both of which require reasoning capabilities from ViFMs.
To adapt ViFMs, originally tailored for discriminative tasks, to the multiple choice QA setting, we follow the VideoCon~\cite{bansal2024videocon} evaluation protocol. Specifically, for each question, we first convert all candidate answers into imperative statements using an LLM (GPT-4o~\cite{hurst2024gpt}). We then compute the similarity between the video embedding and the text embedding of each statement, selecting the answer with the highest similarity score.
As shown in Table~\ref{app_tab:nextqa_star}, \proposed{} achieves substantial performance gains on both NextQA and STAR datasets, demonstrating that~\proposed{} is beneficial for complex, reasoning-intensive tasks.

\begin{table}[h]
\centering
\small
\resizebox{0.99\linewidth}{!}{
\begin{tabular}{l|ccc|ccc|c|c}
\toprule
\multirow{2}{*}{\hspace{13ex}\textbf{Method}}&
\multicolumn{3}{c|}{\textbf{Agent Test}} &
\multicolumn{3}{c|}{\textbf{Action Test}} &
\multirow{2}{*}{\textbf{Chrono}} &
\multirow{2}{*}{\textbf{Avg.}} \\[-2pt] 
& Iden & Bind & Coref & Adv & Bind & Modif & & \\
\midrule \midrule
SGCR-Vid & 82.1 & \textbf{54.4} & \textbf{56.2} & \textbf{74.8} & \textbf{58.0} & \textbf{62.6} & \textbf{57.9} & \textbf{63.7} \\ \midrule
w/o Attribute-level Enhancement & 75.9 & 50.4 & 55.9 & 70.2 & 54.9 & 58.8 & 55.7 & 60.3 \\
w/o VidSG-based Frame Sampling (V) & 62.8 & 42.7 & 53.6 & 72.0 & 46.4 & 50.0 & 52.4 & 54.3 \\
w/o VidSG-based Frame Sampling (C) & \textbf{83.3} & 54.0 & 54.5 & 69.2 & 56.7 & 60.7 & 55.2 & 61.9 \\
\bottomrule
\end{tabular}
}
\vspace{-1ex}
\caption{Ablation studies of semantic grounding of VidSG.}
\vspace{-2ex}
\label{app_tab:ablation}
\end{table}

\subsection{Ablation Studies for Grounding Semantics of Video Scene Graphs}
\label{app_sec:ablation}
\textcolor{black}{
We perform ablation studies to evaluate the individual contributions of Attribute-level Enhancement and VidSG-Based Frame Sampling on the VELOCITI dataset.
For the Attribute-level Enhancement, we trained a model variant that excluded object attributes from the entity representations. For the VidSG-Based Frame Sampling ablation, 
we used widely used uniform frame sampling~\cite{wang2023internvid,wang2022internvideo,wang2024internvideo2}, training the model on uniformly sampled frames from the entire video (i.e., w/o VidSG-based Frame Sampling (V)), which completely overlooks relationships between scene graphs. As shown in Table~\ref{app_tab:ablation}, we observe that incorporating either component leads to a significant performance improvements. The gain from attribute enhancement demonstrates the effectiveness in strengthening the alignment between visual scenes and captions, as discussed in Section 4.1. Likewise, the improvement from VidSG-based sampling confirms the importance of leveraging relationships across scene graphs to select frames with richer relational context. }

\smallskip
\noindent \textbf{Further Exploration of Frame Sampling Ablation. } 
\textcolor{black}{
Beyond uniform frame sampling over the entire video (i.e., w/o VidSG-based Frame Sampling (V)), we further explore the impact of VidSG-based Frame Sampling by conducting ablation studies that sample clip-level frames within a segment where relations within a scene graph are maintained (e.g., $G_1$ in Figure 2 of the main paper), disregarding temporal relationships between scene graphs (i.e., w/o VidSG-based Frame Sampling (C)). This clip-level uniform sampling preserves relational consistency across sampled frames, whereas video-level uniform sampling fails to do so.
As shown in Table~\ref{app_tab:ablation}, we observe that although clip-level uniform sampling yields better performance than video-level uniform sampling, it still falls short of VidSG-Based Frame Sampling (\proposed{}).
This further demonstrates the effectiveness of our sampling strategy in capturing temporal relationships across scene graphs and richer relational information.
}

\begin{table}[h]
\centering
\resizebox{.99\linewidth}{!}{
\begin{tabular}{l c c c c c c c c}
\toprule
\multirow{2}{*}{\textbf{Method}} & \multicolumn{3}{c}{\textbf{Agent Test}} & \multicolumn{3}{c}{\textbf{Action Test}} & \multirow{2}{*}{\textbf{Chrono}} & \multirow{2}{*}{\textbf{Avg.}} \\
\cmidrule(lr){2-4} \cmidrule(lr){5-7}
 & \textbf{Iden} & \textbf{Bind} & \textbf{Coref} & \textbf{Adv} & \textbf{Bind} & \textbf{Modif} & & \\
\midrule
\midrule
Zeroed Masking   & 82.5 & 54.5 & 53.1 & 68.6 & 57.5 & 64.8 & 54.6 & 62.2 \\
\proposed{} & 82.1 & 54.4 & 56.2 & 74.8 & 58.0 & 62.6 & 57.9 & \textbf{63.7} \\
\bottomrule
\end{tabular}
}
\vspace{-1ex}
\caption{Effect of masking all SG tokens at inference.}
\label{app_tab:masking}
\end{table}

\subsection{Causal Analysis of SG Tokens via Masking}
\label{app_sec:sg_token}
As described in Section 4.3 and 4.4, the SG tokens are trained with scene
graph supervision (GT triplets, GT boxes, and Hungarian matching), yet at
inference no such annotation is available and the tokens must encode
relational information directly from raw frames. This raises a key
question: \textit{do the SG tokens genuinely carry structured relational
information at inference time, or do they merely act as generic learned
prompts?} To answer this, we conduct an interventional \emph{SG Token
Masking} experiment: at inference, we mask out all SG tokens and measure
the resulting change in performance. As shown in Table~\ref{app_tab:masking}, masking the SG
tokens degrades the overall average from $63.7$ to $62.2$, but the drops
are \emph{selectively concentrated} in the relational and temporal
categories—Action Adv, Chrono, and Agent Coref—while simpler recognition categories such as Agent Iden and
Agent Bind remain essentially unchanged. If the SG tokens behaved as
generic prompts, masking them would be expected to produce a roughly
uniform degradation across all categories. The selective pattern instead
provides causal, interventional evidence that the SG tokens specifically
encode the relational and temporal information they were trained to
capture, and that this information successfully transfers to inference
without ground-truth scene graph annotations.

\begin{table}[h]
\centering
\resizebox{.99\linewidth}{!}{
\begin{tabular}{l c c c c c c c c}
\toprule
\multirow{2}{*}{\textbf{Method}} & \multicolumn{3}{c}{\textbf{Agent Test}} & \multicolumn{3}{c}{\textbf{Action Test}} & \multirow{2}{*}{\textbf{Chrono}} & \multirow{2}{*}{\textbf{Avg.}} \\
\cmidrule(lr){2-4} \cmidrule(lr){5-7}
 & \textbf{Iden} & \textbf{Bind} & \textbf{Coref} & \textbf{Adv} & \textbf{Bind} & \textbf{Modif} & & \\
\midrule
InternVideo2 & 80.7 & 52.4 & 53.6 & 61.8 & 55.4 & 58.8 & 53.3 & 59.4 \\
\midrule
SG-to-Text ($L_{con}$ only) & 81.7 & 54.1 & 55.0 & 66.8 & 56.7 & 60.3 & 54.7 & 61.3 \\
\textbf{SGCR-Vid} & \textbf{82.1} & \textbf{54.4} & \textbf{56.2} & \textbf{74.8} & \textbf{58.0} & \textbf{62.6} & \textbf{57.9} & \textbf{63.7} \\
\bottomrule
\end{tabular}
}
\vspace{-1ex}
\caption{Isolating the effect of structured modeling under an identical data budget.}
\label{app_tab:different_budget}
\end{table}

\subsection{Isolating the Method under a Fixed Data Budget}
\label{app_sec:same_budget}
A natural question is whether the improvements of~\proposed{}
stem from its structured modeling (the TSG and VSG branches), or simply
from exposing the backbone to the additional $9$K VidSG videos during
fine-tuning. To isolate this factor, we construct a same-budget control
that uses \emph{identical} data to~\proposed{}—the same $32$K
InternVid samples and the same $9$K VidSG videos—but strips away all of
our structured modules (TSG and VSG). Specifically, each VidSG is converted to text
through our SG-to-Text process (e.g., ``adult sitting on floor. adult
holding thin stick'') and treated as an ordinary video--caption pair,
trained with only the vanilla contrastive loss $\mathcal{L}_{\text{con}}$;
no TSG and VSG branches are used. As shown in
Table~\ref{app_tab:different_budget}, this baseline already
improves over the backbone, which we attribute
to the inherently rich relational content of VidSG data. We therefore
acknowledge that the quality of the data itself contributes meaningfully,
and that the gains are not solely a product of structural modeling.
Crucially, however, the full~\proposed{} yields a substantial
further improvement from the \emph{same} data,
with the largest margins on relational and temporal categories
(e.g., Action Adv and Chrono). This confirms that the TSG and VSG
branches are essential for fully exploiting the structured relational and
temporal information that vanilla contrastive learning cannot capture.

\begin{table}[h]
\centering
\resizebox{.99\linewidth}{!}{
\begin{tabular}{l c c c c c c c c}
\toprule
\multirow{2}{*}{\textbf{Metric}} & \multicolumn{3}{c}{\textbf{Agent Test}} & \multicolumn{3}{c}{\textbf{Action Test}} & \multirow{2}{*}{\textbf{Chrono}} & \multirow{2}{*}{\textbf{Avg.}} \\
\cmidrule(lr){2-4} \cmidrule(lr){5-7}
 & \textbf{Iden} & \textbf{Bind} & \textbf{Coref} & \textbf{Adv} & \textbf{Bind} & \textbf{Modif} & & \\
\midrule
Mean & 82.9 & 54.5 & 56.1 & 74.1 & 57.6 & 61.7 & 57.9 & \textbf{63.5} \\
Std & $\pm$0.7 & $\pm$0.1 & $\pm$0.1 & $\pm$0.7 & $\pm$0.3 & $\pm$0.8 & $\pm$0.2 & \textbf{$\pm$0.2} \\
\bottomrule
\end{tabular}
}
\vspace{-1ex}
\caption{Mean and Standard Deviation across categories.}
\label{app_tab:three_run}
\end{table}

\subsection{Robustness across Random Seeds}
\label{app_sec:random_seed}
To assess the statistical stability of~\proposed{}, we run
$\text{InternVideo2}_{{26M}}$+\proposed{} on the VELOCITI
dataset with three different random seeds (i.e., 51, 53, 49) and report the mean and
standard deviation for each category in Table~\ref{app_tab:three_run}. The overall average is
$63.5$ with a standard deviation of only $\pm0.2$, and every category
exhibits a small standard deviation. These results
indicate that the improvements of \textsc{SGCR-Vid} are robust across
seeds rather than artifacts of a particular random initialization. Note that Table 1 of the main paper reports a single representative run, whereas the
values here are averaged over three seeds; the small difference in the
overall average falls within the reported standard
deviation, further supporting the stability of our results.

\begin{figure*}[h!]
\centering
\vspace{-2.3ex}
    \centering
    \includegraphics[width=0.92\textwidth]{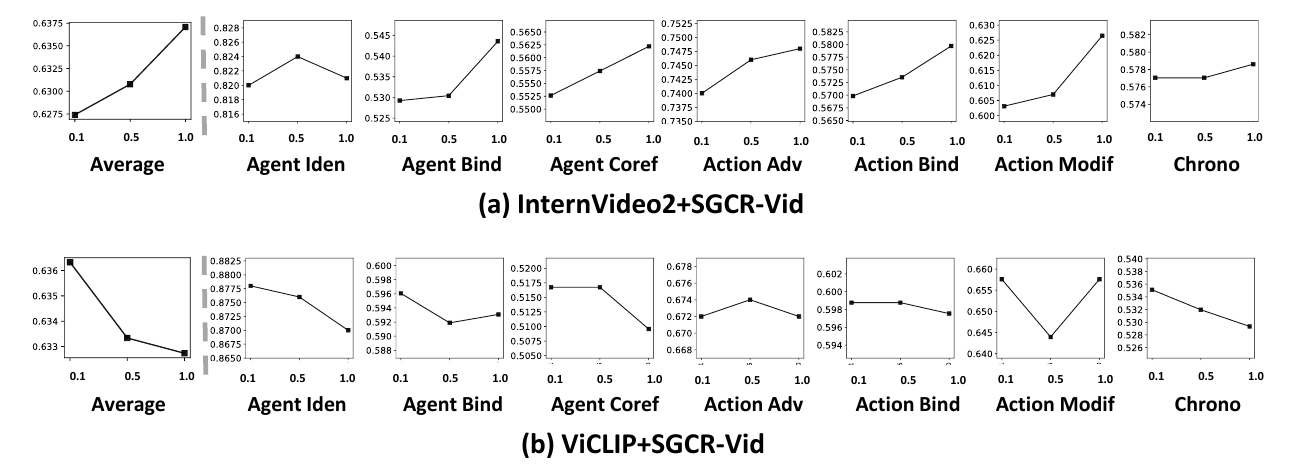}
    \vspace{-2.3ex}
    \caption{Performance over different $\alpha$ values.}
    \label{fig:hyper_alpha}
\end{figure*}

\begin{figure*}[h!]
\centering
\vspace{-2.3ex}
    \centering
    \includegraphics[width=0.92\textwidth]{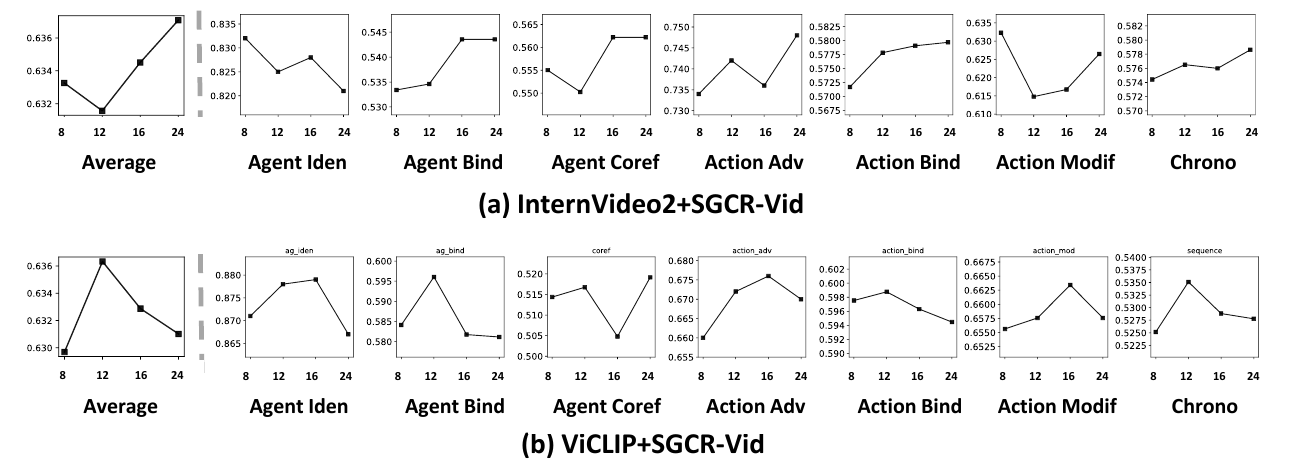}
    \vspace{-2.3ex}
    \caption{Performance over different $S'$ values.}
    \label{fig:hyper_SG}
    \vspace{-2ex}
\end{figure*}

\subsection{Hyperparameter Sensitivity}
\label{app_sec:hyperparameter}

\proposed{} has two key hyperparameters: the loss coefficient for the VSG branch ($\alpha$) and the number of SG tokens assigned per frame ($S'$). To investigate their impact, we evaluate performance changes across different hyperparameter values on the VELOCITI dataset using InternVideo2+~\proposed{} and ViCLIP+\proposed{}.

\noindent \textbf{Loss coefficient for the VSG branch ($\alpha$). } Figure~\ref{fig:hyper_alpha} shows how varying $\alpha$ affects performance. We observe that, on average, performance of InternVideo2+\proposed{} improves as $\alpha$ increases, while ViCLIP+\proposed{} achieves better results with smaller $\alpha$ values. We attribute this difference to the fact that InternVideo2's video encoder has a deeper layer, with 40 layers compared to ViCLIP's 12 layers. Therefore, InternVideo2 requires a larger $\alpha$ to achieve effective training. On the other hand, increasing $\alpha$ in ViCLIP may cause overfitting due to its shallower architecture, which leads to a drop in performance.

\noindent \textbf{Number of SG tokens ($S'$). } Figure~\ref{fig:hyper_SG} shows the effect of varying the number of SG tokens per frame. We observe that InternVideo2+\proposed{} achieves its highest average performance with 24 SG tokens, while ViCLIP+\proposed{} performs best using 12 SG tokens rather than a larger number. This suggests that simply increasing or decreasing the number of SG tokens does not guarantee better performance. 
\textcolor{black}{Rather, the optimal number of SG tokens depends on the model architecture.}

Overall, we observe that the best performance of both models varies across different subtypes as the hyperparameters are adjusted. Considering that each subtype requires different reasoning, this indicates that the impact of hyperparameter changes on reasoning differs accordingly. 

\subsection{Additional Qualitative Results for Contribution of SG Tokens}
\label{app_sec:qualitative}
\begin{figure*}[tp]
\centering
\vspace{-2.3ex}
    \centering
    \includegraphics[width=0.82\textwidth]{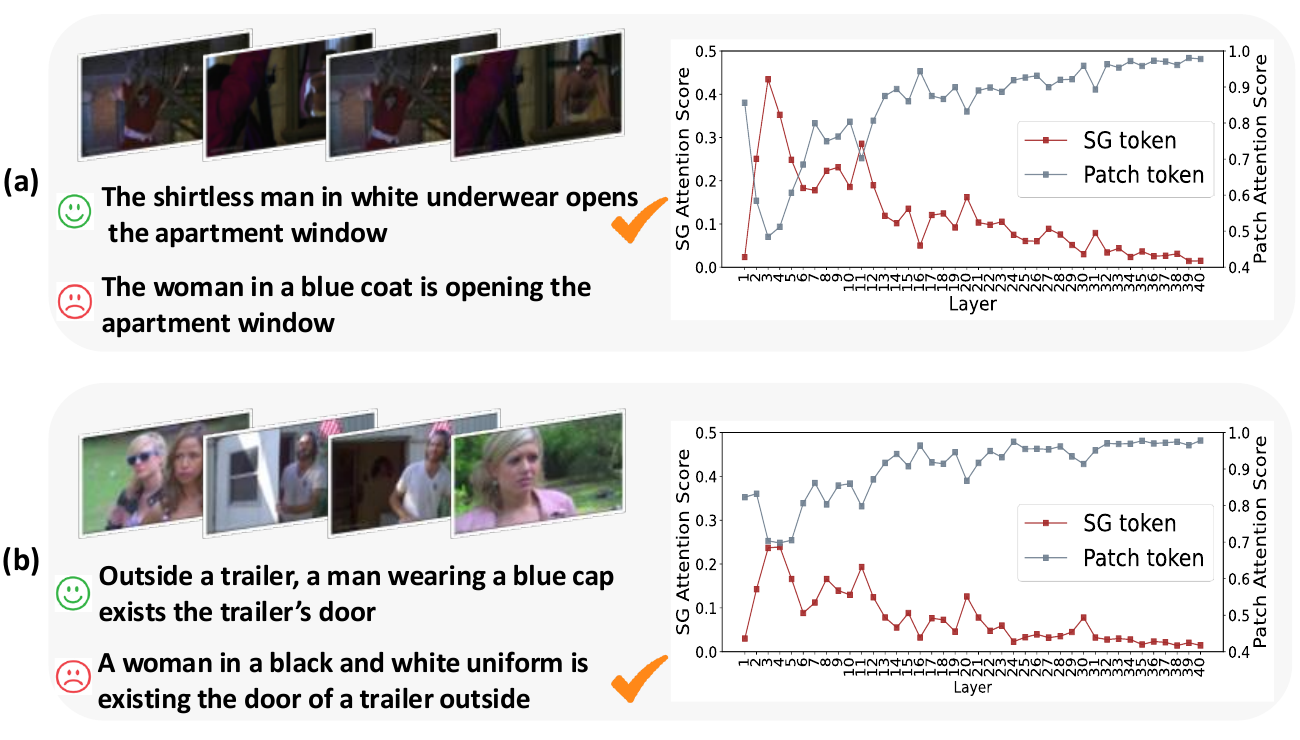}
    \vspace{-2.3ex}
    \caption{(a) Correctly predicted case, (b) Incorrectly predicted case of $\text{InternVideo2}_{\tiny 26M}$+\proposed{}.}
    \label{fig:qual_1}
    \vspace{-1.5ex}
\end{figure*}

\begin{figure*}[tp]
\centering
    \centering
    \includegraphics[width=0.82\textwidth]{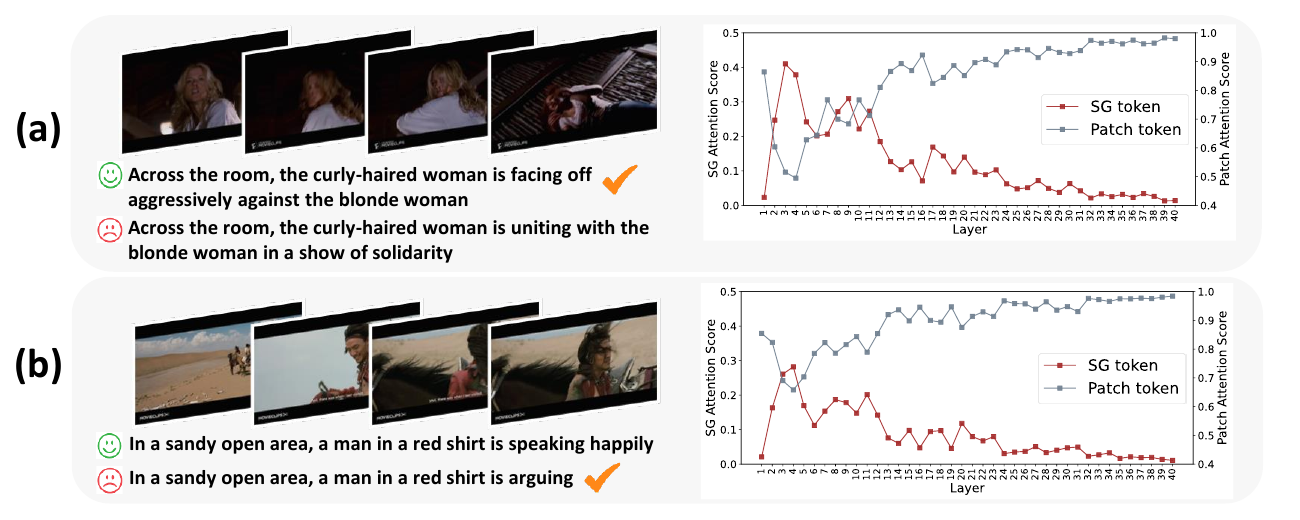}
    \vspace{-2.3ex}
    \caption{(a) Correctly predicted case, (b) Incorrectly predicted case of $\text{InternVideo2}_{\tiny 26M}$+\proposed{}.}
    \label{fig:qual_2}
\end{figure*}

\begin{figure*}[tp]
\centering
    \centering
    \includegraphics[width=0.82\textwidth]{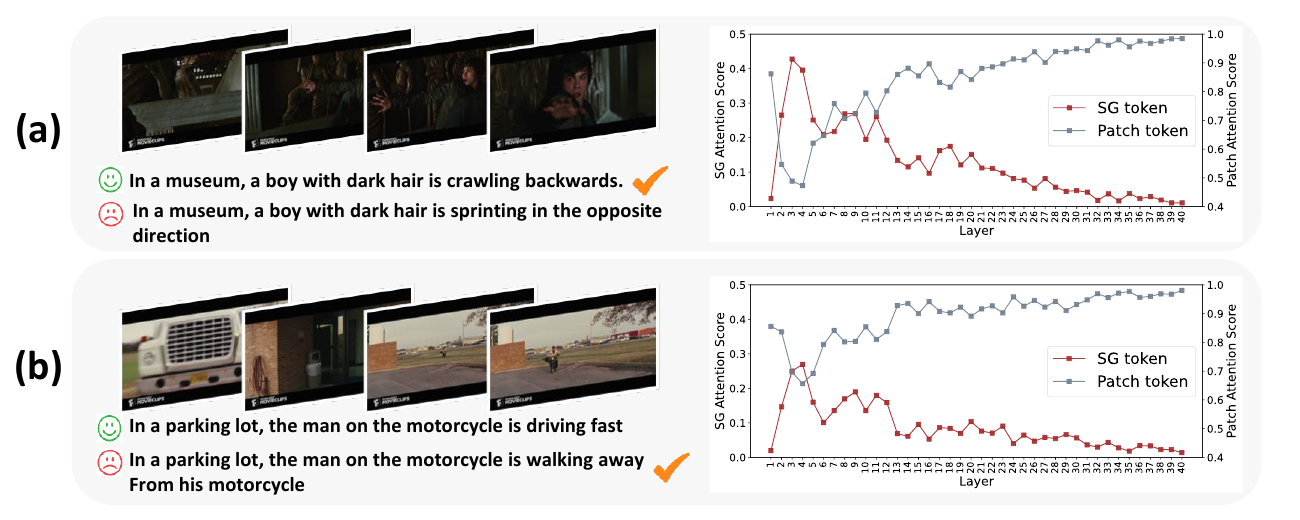}
    \vspace{-2.3ex}
    \caption{(a) Correctly predicted case, (b) Incorrectly predicted case of $\text{InternVideo2}_{\tiny 26M}$+\proposed{}.}
    \label{fig:qual_3}
\end{figure*}

\begin{figure*}[tp]
\centering
    \centering
    \includegraphics[width=0.82\textwidth]{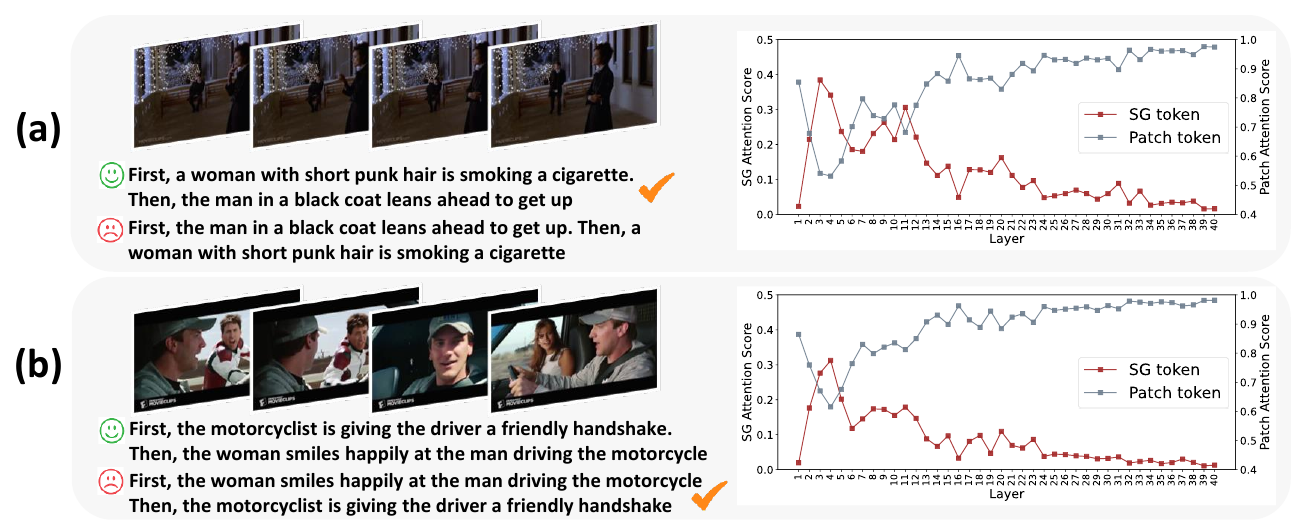}
    \vspace{-1.3ex}
    \caption{(a) Correctly predicted case, (b) Incorrectly predicted case of $\text{InternVideo2}_{\tiny 26M}$+\proposed{}.}
    \label{fig:qual_4}
\end{figure*}

\begin{figure*}[tp]
\centering
    \centering
    \includegraphics[width=0.82\textwidth]{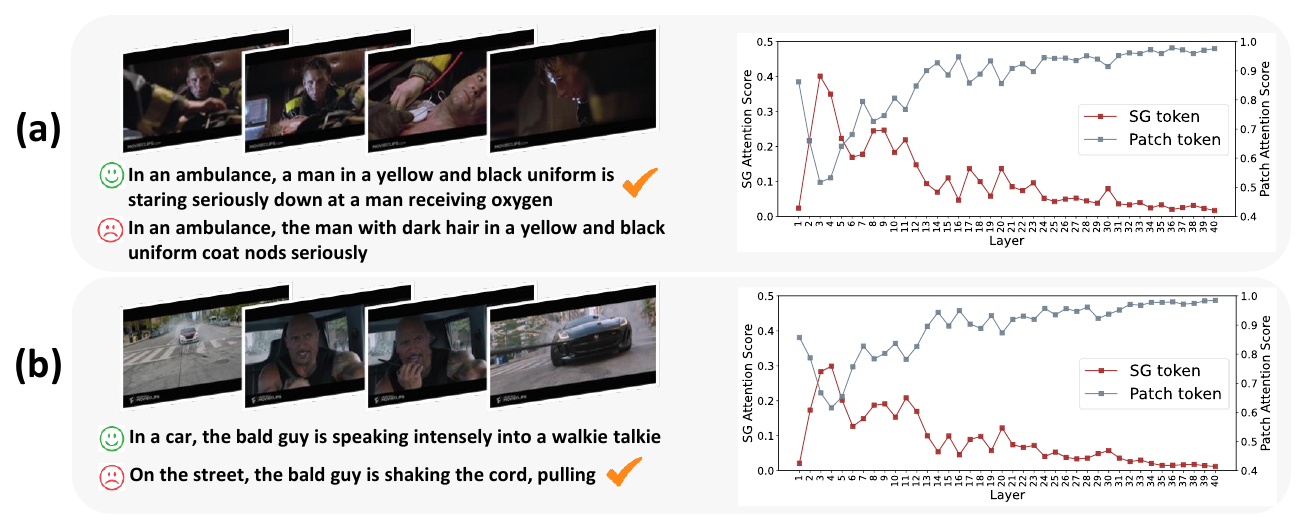}
    \vspace{-1.3ex}
    \caption{(a) Correctly predicted case, (b) Incorrectly predicted case of $\text{InternVideo2}_{\tiny 26M}$+\proposed{}.}
    \label{fig:qual_5}
\end{figure*}

In Section 5.4 of the main paper, we analyzed the relative contribution of the SG token compared to the patch token in terms of the CLS token in the video encoder. We observed that, in both correctly predicted cases (a) and incorrectly predicted cases (b), the SG token had a higher contribution in the lower layers. Furthermore, in the correctly predicted cases, we observed that the SG token contributed more in the early layers compared to the incorrectly predicted cases. In this section, we provide additional results to further consolidate these observations, shown in Figure~\ref{fig:qual_1}-~\ref{fig:qual_5}.

\section{Additional Discussion}
\label{app_sec:mllm_discussion}
\noindent \textbf{Extension to Multimodal Large Language Models (MLLMs).} 
Similar to the discussion in Section 1 of the main paper for CLIP-style video-language models, we suspect that \textit{video-based MLLMs may also require specialized architectural or training designs to improve compositional reasoning, rather than relying on larger datasets}. This is because within the MLLM community, several studies~\cite{kim2026compodistill,mishra2025scramble,mitra2024compositional} have focused on improving compositional reasoning through explicit model design rather than simply increasing the scale of training data. For instance, CompoDistill~\cite{kim2026compodistill} reveals that merely scaling data does not effectively enhance the compositional reasoning ability of MLLMs, leading to the introduction of a specific method (i.e., attention loss).

In this regard, video scene graph datasets could serve as a promising resource for improving compositional reasoning, akin to \proposed{}.
However, due to inherent differences in training objectives and model architectures between video-based MLLMs and video–language models (e.g., MLLMs feed a large number of visual tokens into an LLM decoder, whose redundancy and efficiency have been actively studied~\cite{kim2026and,kim2026sink,kim2026token}), it is non-trivial to directly apply~\proposed{} to video-based MLLMs. Nevertheless, we believe that, by carefully designing methods tailored to video-based MLLMs for the TSG and VSG branches (e.g., converting scene-graph-derived positives and negatives into preference pairs and optimizing them with DPO~\cite{rafailov2023direct}), the compositional reasoning of video-based MLLMs could be improved using only a small amount of video scene graph data, which we leave for future work.

\smallskip
\noindent \textbf{Annotation Cost and Scalability of Video Scene Graph Data. }
To evaluate the efficiency of the data generation process—while training efficiency is addressed in the main paper—we compare the annotation costs of video scene graph datasets with those of video–text pair datasets and examine their scalability. Video scene graph datasets generally require higher per-video annotation costs because they require labeling object trajectories of bounding boxes as well as action categories, whereas video–text pair datasets only require textual descriptions of videos. However, given that video–text pair datasets (e.g., 200M samples \cite{wang2023internvid}) are tens of thousands of times larger than existing video scene graph datasets (e.g., 9K samples), a fine-grained comparison of annotation cost between the two is challenging.

Nevertheless, \textit{we argue that this distinction is becoming less critical in practice.} 
This is because recent advances in high-intelligence agent tools, such as Large Language Models~\cite{hurst2024gpt}, have enabled automatic dataset curation for both video–text pair datasets~\cite{wang2023internvid,wang2024internvideo2} and video scene graph datasets~\cite{nguyen2024hig,kim2025weakly}, substantially reducing human annotation effort. For example, NL-VSGG~\cite{kim2025weakly} automatically constructs video scene graph annotations from video–text pairs by leveraging Large Language Models~\cite{hurst2024gpt} and vision–language models~\cite{doveh2023dense}. Similarly, HIG~\cite{nguyen2024hig} employs RoIAlign, an advanced technique, using GPT4RoI~\cite{zhang2025gpt4roiinstructiontuninglarge} to extract bounding boxes along with object and action classes, producing complete video scene graph datasets.

In this context, \proposed{} could scale more effectively with video scene graph datasets by leveraging these automatic curation pipelines. On the other hand, although video–text pair datasets can also be expanded via automatic curation, scaling alone does not necessarily guarantee improved compositional reasoning in ViFMs, as discussed in Section 1 of the main paper, and often incurs prohibitive training costs for ViFMs, which limits practicality. Last but not least, we emphasize that our goal is not to scale video scene graph datasets per se, but rather to investigate whether a small yet high-quality structured relational dataset (i.e., video scene graph dataset) can enhance the compositional reasoning capabilities of ViFMs, leading us to propose a method~\proposed{}.

\section{Limitation and Future Work}
\label{app_sec:limitation}
Our approach has two main limitations.
\textcolor{black}{
\textbf{First}, \proposed{} depends on the availability of manually annotated VidSG data. Since such datasets are still relatively limited in size and domain coverage, the approach may not fully capture the diversity of real-world videos.
\textit{However, we'd like to emphasize that this limitation is not fundamental to the method itself}. In fact, the consistent improvements achieved with only 9K annotated videos indicate that~\proposed{} is highly data-efficient and robust even under data-scarce conditions. As larger or automatically generated VidSG datasets become available—as discussed in Appendix \ref{app_sec:mllm_discussion}—~\proposed{} could naturally scale to broader domains and further amplify its advantages.}
\textbf{Second}, our motivating analysis compares publicly released checkpoints that
differ in pretraining scale but, in some cases, also in data composition and
training schedule (Figure 1(b)). A controlled sweep---%
pretraining a single architecture from scratch at several data scales---would
isolate the effect of data volume more cleanly, but is computationally
prohibitive at the 400M-pair scale. We therefore state our finding as
``scaling is not sufficient'' rather than ``scaling does not help,'' and we
report in Section 5.2 the one backbone--benchmark pair in our
study for which scaling does improve compositional reasoning.

As future work, we plan to work on enhancing the compositional reasoning capabilities of Multimodal Large Language Models (MLLMs)~\cite{xu2024pllava,lin2023video} designed for video understanding, as prior works~\cite{saravanan2025,li2024vitatecs} have shown that current MLLMs still struggle with compositional reasoning. Building on our approach, a promising direction is to explore whether even a small amount of high-quality data can also effectively enhance the compositional reasoning abilities of MLLMs. 

\end{document}